\documentclass[letterpaper]{article} 

\usepackage{aaai2027}  
\usepackage[hyphens]{url}  
\usepackage{graphicx} 
\usepackage{natbib}  
\usepackage{caption} 
\usepackage{amsmath}
\usepackage{amssymb}
\usepackage{amsfonts}
\usepackage{amsthm}
\usepackage{bm}
\newtheorem{proposition}{Proposition}
\newtheorem{theorem}{Theorem}
\newtheorem{corollary}{Corollary}
\newtheorem{lemma}{Lemma}
\newtheorem{assumption}{Assumption}
\newtheorem{remark}{Remark}
\usepackage{algorithm}
\usepackage{algorithmic}

\usepackage{newfloat}
\usepackage{listings}
\DeclareCaptionStyle{ruled}{labelfont=normalfont,labelsep=colon,strut=off} 
\floatstyle{ruled}
\newfloat{listing}{tb}{lst}{}
\floatname{listing}{Listing}

\usepackage{booktabs}
\usepackage{tabularx}
\newcolumntype{Y}{>{\centering\arraybackslash}X}

\title{Coverage as a Constraint: Learning Dual-Ascent Calibration\\
for Conformal Quantile Forecasting}

\author{
    Zhi{}jin Wang\textsuperscript{\rm 1},
    Senzhen Wu\textsuperscript{\rm 1},
    Jing Cao\textsuperscript{\rm 1},
    Ruyu Liu\textsuperscript{\rm 2},
    Xiufeng Liu\textsuperscript{\rm 2}\corresponding
}
\affiliations{
    \textsuperscript{\rm 1}College of Computer Engineering, Jimei University, Xiamen 361021, China\\
    \textsuperscript{\rm 2}Department of Technology, Management and Economics, Technical University of Denmark,\\
    2800 Kgs. Lyngby, Denmark\\
    zhi{}jin@jmu.edu.cn, szwbyte@gmail.com, ruyli@dtu.dk, xiufeng@ieee.org
}

\begin{document}

\maketitle

\begin{abstract}
   Probabilistic time-series forecasting needs prediction intervals with distribution-free coverage guarantees. Split conformal prediction provides them through a frozen calibration constant that cannot adapt to forecast horizons, variables, or drift, while Adaptive Conformal Inference (ACI) adapts a single symmetric scale online. We introduce \emph{LaCQF} (Lagrangian Conformal Quantile Forecaster), which casts the two \emph{one-sided} coverage requirements as explicit constraints of a stochastic program whose exact penalties are per-side pinball objectives. From this one program LaCQF derives three components: a calibration-aware Lagrangian training loss for the quantile backbone, asymmetric margins $q_{\text{lo}}, q_{\text{hi}}\in\mathbb{R}^{H\times V}$ warm-started \emph{per (horizon, variable) cell} by split conformal on the validation set, and an online update that shifts each side's margin tensor by a pooled, multiplier-type step, so that an over-covered side can tighten on its own. We prove (i)~that the training loss is minimized exactly at the nominal per-side quantiles and that its miss weight $2/\alpha$ is the \emph{unique} weight with this property; (ii)~that the online margin update coincides exactly with gradient descent on that loss after the step-size rescaling $\gamma=(\lambda_{\text{pin}}+2\lambda_{\text{cal}}/\alpha)\,\eta$; and (iii)~an ACI-type coverage-tracking bound of order $O(1/(\gamma T))$ under arbitrary shift, which for the deployed projected update guards against under-coverage. Across eight benchmarks, and in a backbone-controlled comparison over three seeds, LaCQF reaches near-nominal coverage (0.897 vs.\ 0.855--0.879 for no calibration, split conformal and ACI on identical weights) with the best Winkler score. Its intervals are not narrower at unequal coverage, but they are narrower at matched coverage, and the Winkler advantage grows with the horizon and the number of variables.
\end{abstract}

\section{Introduction}
\label{sec:intro}

\begin{figure}[t]
   \centering
   \includegraphics[width=\columnwidth,height=1.9in,keepaspectratio]{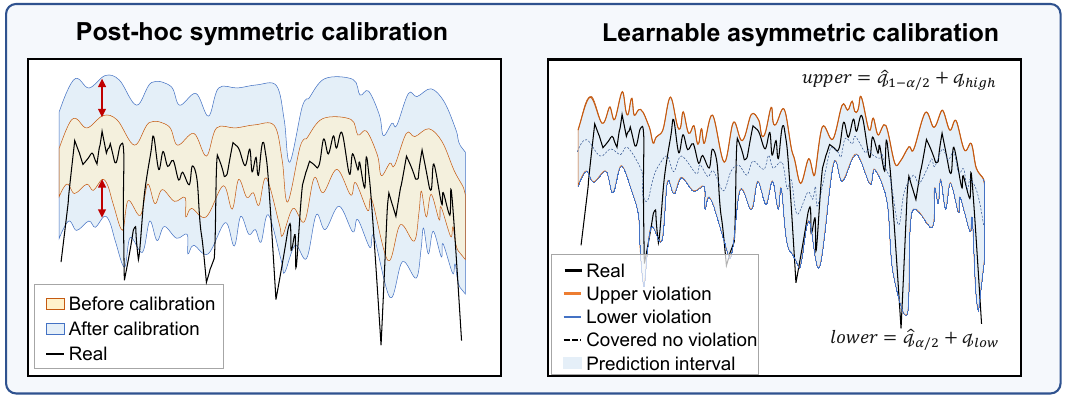}
   \caption{Symmetric post-hoc calibration versus LaCQF's asymmetric calibration. A symmetric rule applies one scalar to both sides and must widen both to repair one. LaCQF keeps a per-cell margin profile (from the warm start) and shifts each side separately online, so an over-covered side can tighten while the other side is unchanged.}
   \label{fig:introduction}
\end{figure}

Probabilistic time-series forecasting underpins sequential decisions such as committing generation against demand forecasts. Decision makers act on an \emph{interval}, which should cover the realized value at a target frequency (\emph{coverage}) and be as narrow as possible (\emph{sharpness}). Distribution shift, multivariate coupling, and long horizons make both hard to achieve at once.

Conformal prediction~\citep{vovk2005algorithmic,shafer2008tutorial,lei2018distribution} is the standard tool for distribution-free uncertainty quantification: the empirical $\lceil(1-\alpha)(n+1)\rceil$-th quantile of held-out nonconformity scores yields finite-sample marginal coverage under exchangeability. Conformal Quantile Regression (\textsc{Cqr})~\citep{romano2019conformalized,sesia2020comparison} trains a quantile backbone and adjusts its interval by a scalar $q$. Three issues remain in forecasting. The calibration slice is \emph{fixed}, so $q$ becomes stale under drift; a single $q$ averages over \emph{all horizons and variables}; and calibration labels are taken from training.

\emph{Adaptive Conformal Inference} (\textsc{Aci})~\citep{gibbs2021adaptive} addresses drift with the online update $\sigma_t = \sigma_{t-1} + \gamma (\mathrm{err}_t - \alpha)$. Yet $\sigma_t$ is one number: it encodes no horizon- or variable-specific difficulty and moves both sides of the interval together, so it cannot tighten the lower or upper side alone.

We view coverage as a pair of \emph{one-sided constraints}: the lower and upper bounds must each be violated with probability at most $\alpha/2$. This view separates the constraints from the width objective and makes the sign of each side's error explicit (Figure~\ref{fig:introduction}).

\paragraph{Our proposal.}
\emph{LaCQF} casts calibration as a \emph{constrained stochastic program} (minimize width subject to two one-sided coverage constraints). Its exact penalties are the per-side pinball objectives, and projected subgradient descent on them has the form of a projected multiplier (dual-ascent) update, which we use as the online rule. LaCQF keeps one margin pair $(q_{\text{lo}}^{(t,v)}, q_{\text{hi}}^{(t,v)})$ per (horizon, variable) cell. The per-cell profile is set by a split-conformal warm start on the validation split; online, each side's margin tensor is shifted by a pooled scalar step on that side's violation rate. The rule (i)~needs no calibration split beyond the standard validation set; (ii)~trains the backbone with a calibration-aware Lagrangian loss; (iii)~exposes horizon- and variable-specific difficulty through the margins; and (iv)~moves $q_{\text{lo}}$ and $q_{\text{hi}}$ independently, so an over-covered side tightens on its own, which no-calibration and split conformal (frozen) and ACI (one symmetric scalar) cannot do.

\paragraph{Why a Lagrangian view?}
The reformulation makes three things explicit. (i)~Coverage is a one-sided constraint, not a regression target, so lower- and upper-side errors are handled with their signs. (ii)~The one-sided pinball objectives are the \emph{exact penalties} of the constraints (the Rockafellar--Uryasev quantile formulation~\citep{rockafellar2000optimization}), so minimizing them solves the constrained program. (iii)~The update is interpretable: a margin moves outward when its side is under-covered and inward when it is over-covered. \textsc{Aci} is recovered as the single symmetric scalar special case (Corollary~\ref{cor:aci}).

\paragraph{Contributions.}
\begin{itemize}
   \item We cast conformal calibration as a program with two one-sided coverage constraints whose exact penalties are the per-side pinball objectives, and derive the training loss, warm start, and online update of \emph{LaCQF} from it (Secs.~\ref{sec:background}--\ref{sec:method}).
   \item We prove that the loss is \emph{consistent} at the nominal per-side quantiles with $2/\alpha$ the \emph{unique} consistent miss weight, and that the online update and gradient descent on the loss generate \emph{identical iterates} after an explicit step rescaling; we extend the ACI tracking argument to the EMA-smoothed, projected per-side update (Sec.~\ref{sec:theory}).
   \item On eight benchmarks, including a backbone-controlled comparison over three seeds and a horizon sweep, LaCQF attains near-nominal coverage with the best Winkler score; its advantage in the coverage--Winkler trade-off grows with horizon and dimension (Sec.~\ref{sec:exp}).
\end{itemize}

\section{Related Work}
\label{sec:related}

\paragraph{Conformal prediction for time series.}
Split conformal~\citep{vovk2005algorithmic,papadopoulos2002inductive} gives finite-sample marginal coverage but is brittle under drift. \textsc{Aci}~\citep{gibbs2021adaptive} adapts a single scale online; related schemes include \textsc{Enbpi}~\citep{xu2021conformal}, sequential predictive conformal inference~\citep{xu2023sequential}, expert aggregation~\citep{zaffran2022adaptive}, and analyses beyond exchangeability~\citep{barber2023}. For multi-horizon forecasts, \textsc{Cf-Rnn}~\citep{stankeviciute2021} calibrates each horizon with a Bonferroni correction and CopulaCPTS~\citep{sun2024copula} models the dependence across horizons. Per-side asymmetric \textsc{Cqr} exists in the batch setting~\citep{sesia2020comparison}, and conformal risk control~\citep{angelopoulos2024crc} calibrates general monotone losses. Closest to our update, Conformal PID~\citep{angelopoulos2023conformal} tracks the lower and upper quantile levels separately by online gradient descent on the quantile loss of the deployed radius, adding an integrator and a scorecaster; Error-quantified Conformal Inference~\citep{wu2025eqci} also uses quantile-loss feedback and builds asymmetric two-sided intervals. LaCQF differs in deriving the online step, the warm start, and the backbone's training loss from one constrained program, and in proving that the training loss and the online step target the same per-side quantiles with an exact step-size correspondence.

\paragraph{Constrained learning and forecasting backbones.}
Primal--dual and subgradient methods~\citep{nedic2009subgradient} underlie constrained learning in SVMs~\citep{cortes1995support}, constrained RL~\citep{achiam2017constrained,tessler2019reward}, and adversarial training~\citep{madry2018towards}. The Rockafellar--Uryasev formulation~\citep{rockafellar2000optimization} shows that a quantile solves a linear program with the pinball loss~\citep{koenker1978regression} as exact penalty; our analysis builds on this fact. Forecasting backbones range from AR and LSTM to PatchTST~\citep{nie2023patchtst}, iTransformer~\citep{liu2024itransformer}, and DLinear~\citep{zeng2023dlinear}; LaCQF works with any backbone that emits two quantiles, and proper scoring rules~\citep{gneiting2007strict} provide our evaluation criteria.

\section{Background: Asymmetric Conformal Calibration as Constrained Optimization}
\label{sec:background}

\paragraph{Notation.}
Let $X\in\mathbb{R}^{L\times V}$ be a lookback window of length $L$ and $Y\in\mathbb{R}^{H\times V}$ the corresponding $H$-step, $V$-variate target. A quantile backbone $\hat f_\theta$ outputs lower and upper quantile estimates $\hat Y^{\mathrm{lo}},\hat Y^{\mathrm{hi}}\in\mathbb{R}^{H\times V}$. Define the per-cell \emph{one-sided scores}
\begin{equation}
   S^{\mathrm{lo}} = Y - \hat Y^{\mathrm{lo}}, \qquad
   S^{\mathrm{hi}} = Y - \hat Y^{\mathrm{hi}},
   \label{eq:scores}
\end{equation}
both in $\mathbb{R}^{H\times V}$. We seek asymmetric conformal margins $q_{\text{lo}}, q_{\text{hi}}\in\mathbb{R}^{H\times V}$ such that the prediction interval $\hat C = [\hat Y^{\mathrm{lo}}+q_{\text{lo}},\, \hat Y^{\mathrm{hi}}+q_{\text{hi}}]$ satisfies the two one-sided coverage requirements
\begin{align}
   \Pr\bigl\{S^{\mathrm{lo},(t,v)} < q_{\text{lo}}^{(t,v)}\bigr\} & \le \alpha/2,
   \label{eq:cons-lo}                                                          \\
   \Pr\bigl\{S^{\mathrm{hi},(t,v)} > q_{\text{hi}}^{(t,v)}\bigr\} & \le \alpha/2,
   \label{eq:cons-hi}
\end{align}
for every cell $(t,v)$. In the typical regime $q_{\text{lo}}\le 0$ and $q_{\text{hi}}\ge 0$; moving $q_{\text{lo}}$ toward $0$ \emph{shrinks} the interval from below, and the two margins are decoupled.

\paragraph{The CQR and ACI views.}
Classical CQR~\citep{romano2019conformalized} trains $\hat f_\theta$ with the pinball loss at levels $\alpha/2$ and $1-\alpha/2$, then selects a single scalar $\hat q$ from a held-out set as the $(1-\alpha)$-quantile of the two-sided scores $\max\bigl(\hat Y^{\mathrm{lo}}-Y,\; Y-\hat Y^{\mathrm{hi}}\bigr)$; the interval $[\hat Y^{\mathrm{lo}}-\hat q,\,\hat Y^{\mathrm{hi}}+\hat q]$ applies the frozen scalar symmetrically on both sides, \emph{blind} to cell-level difficulty and to asymmetric coverage patterns. ACI~\citep{gibbs2021adaptive} restores adaptivity with a scalar $\sigma_t$ updated by $\sigma_{t+1} = \sigma_t + \gamma (\mathrm{err}_t - \alpha)$, $\mathrm{err}_t = \mathbf{1}\{Y_t\notin\hat C_t\}$, scaling the interval as $\hat C_t = [\hat Y^{\mathrm{lo}}_t - \sigma_t,\, \hat Y^{\mathrm{hi}}_t + \sigma_t]$. Three limitations are intrinsic: (i)~$\sigma$ is scalar, (ii)~the symmetric update does not respect the one-sided nature of the coverage constraint, and (iii)~when over-covered it shrinks the interval only \emph{symmetrically}; it cannot tighten one side alone.

\paragraph{An asymmetric constrained-optimization reformulation.}
We rewrite calibration as a constrained stochastic program: among all margins that satisfy the one-sided requirements, pick the sharpest,
\begin{align}
   \min_{q_{\text{lo}},\,q_{\text{hi}}}\;
    & \frac{1}{HV}\sum_{t,v}\bigl(q_{\text{hi}}^{(t,v)} - q_{\text{lo}}^{(t,v)}\bigr)
   \quad \text{s.t. } \eqref{eq:cons-lo}\text{--}\eqref{eq:cons-hi},
   \label{eq:program}
\end{align}
since the expected interval width equals a backbone-dependent constant plus the mean margin gap. Problem~\eqref{eq:program} is the interval analogue of the quantile linear program of \citet{rockafellar2000optimization}: its solution is the pair of one-sided score quantiles, and its \emph{exact penalty} is the pair of pinball objectives
\begin{equation}
   J_{\text{lo/hi}}(q) = \mathbb{E}\Bigl[\tfrac{1}{HV}\!\sum_{t,v}\rho_{\tau_{\text{lo/hi}}}\bigl(S^{\mathrm{lo/hi},(t,v)}-q^{(t,v)}\bigr)\Bigr],
   \label{eq:Jlo}
\end{equation}
with $\tau_{\text{lo}}=\alpha/2$, $\tau_{\text{hi}}=1-\alpha/2$, where $\rho_\tau(r)=\max\{\tau r,(\tau-1)r\}$ is the pinball loss~\citep{koenker1978regression}. Minimizing $J_{\text{lo}}+J_{\text{hi}}$ solves \eqref{eq:program} exactly (Proposition~\ref{prop:program}), and the (sub)gradient of each objective is precisely the \emph{one-sided coverage residual}, $\nabla J_{\text{lo}} = \Pr\{S^{\mathrm{lo}}<q_{\text{lo}}\} - \alpha/2$ and $\nabla J_{\text{hi}} = \alpha/2 - \Pr\{S^{\mathrm{hi}}>q_{\text{hi}}\}$, cell by cell. Hence projected subgradient \emph{descent} on the exact penalty, with the margins as primal variables, has the same form as a projected \emph{dual-ascent} (multiplier) update driven by the one-sided violation excess; we keep the name ``dual ascent'' for this form, and Sec.~\ref{sec:method} applies it online. The associated per-batch \emph{Lagrangian training loss} is
\begin{align}
   \mathcal{L}_n(\theta)
    & = \lambda_{\text{pin}}\,\mathcal{L}_{\mathrm{pinball}}(\theta;\mathcal{B}_n)
   + \lambda_{\text{lo}}\,\mathcal{C}_{\text{lo}}(\theta;\mathcal{B}_n) \notag                          \\
    & \quad + \lambda_{\text{up}}\,\mathcal{C}_{\text{up}}(\theta;\mathcal{B}_n)
   + \lambda_{\text{cross}}\,\mathcal{X}(\theta;\mathcal{B}_n),
   \label{eq:lagrangian}
\end{align}
where $\mathcal{C}_{\text{lo}} = \frac{2}{\alpha}\,\overline{(\hat Y^{\mathrm{lo}}-Y)_+} + \tfrac12\overline{(\hat Y^{\mathrm{hi}}-\hat Y^{\mathrm{lo}})}$ penalizes lower-side misses at the exact-penalty weight $2/\alpha$ plus half the interval width, $\mathcal{C}_{\text{up}}$ is its upper-side mirror, and $\mathcal{X}$ penalizes quantile crossing ($\overline{\,\cdot\,}$ denotes the batch--cell mean, $(\cdot)_+ = \max\{\cdot,0\}$). The two calibration terms sum to the classical interval (Winkler) score~\citep{gneiting2007strict}, split side by side so each bound can be calibrated independently.

\paragraph{Why the reformulation is useful.}
Two algorithmic mechanisms become available and can be compared exactly: \textbf{Mechanism A} (online dual ascent, used by LaCQF) updates $(q_{\text{lo}}, q_{\text{hi}})$ by a projected stochastic step along the empirical coverage residual (a side widens when its violation rate exceeds $\alpha/2$ and moves inward when it falls below), while \textbf{Mechanism B} (gradient descent on the Lagrangian loss) treats the margins as learnable parameters updated by backpropagation of \eqref{eq:lagrangian} through the calibrated bounds. Theorem~\ref{thm:equiv} shows that their update directions are \emph{exactly proportional}, so they generate identical iterates once the step sizes are matched.

\section{LaCQF: Calibrating While Training}
\label{sec:method}

\begin{figure}[t]
   \centering
   \includegraphics[width=0.9\columnwidth]{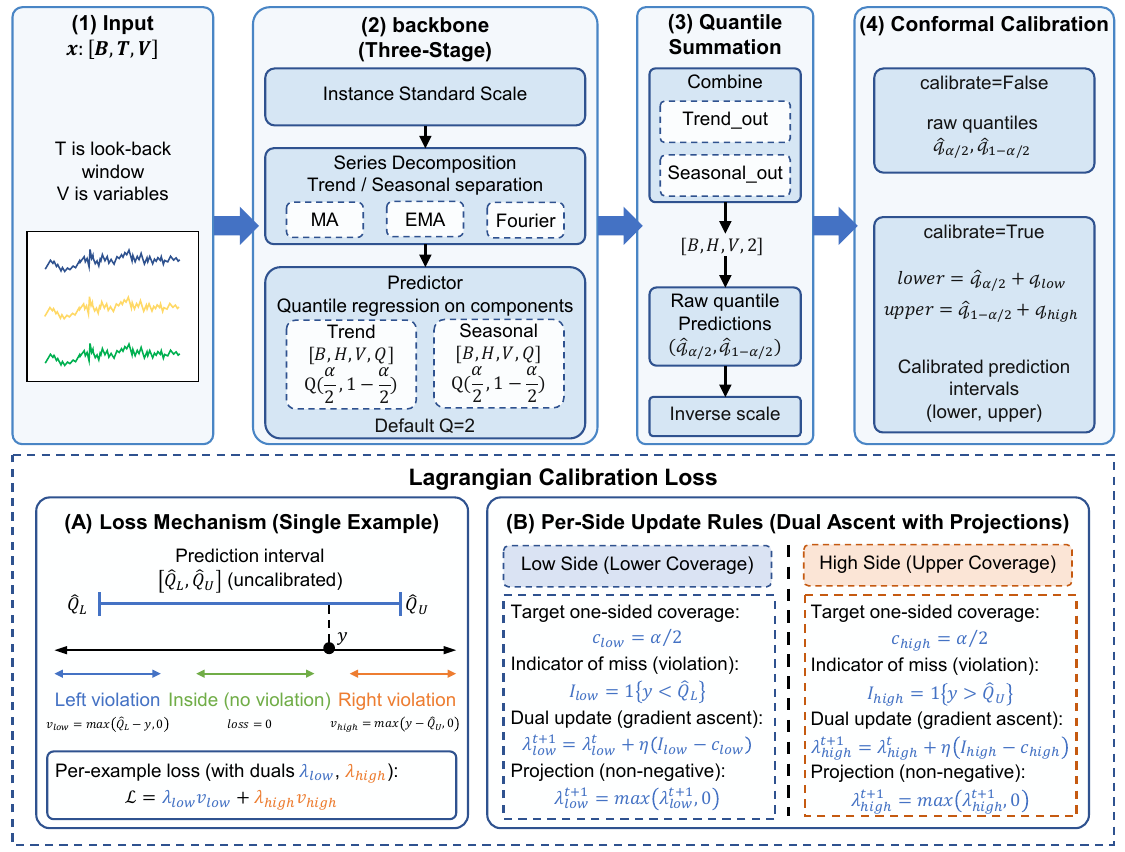}
   \caption{Computation flow of LaCQF. The backbone is trained on the Lagrangian loss (pinball, per-side miss/width penalties, crossing penalty); the margins $(q_{\text{lo}},q_{\text{hi}})$ are warm-started per cell and then shifted online, per side, by the pooled one-sided coverage error.}
   \label{fig:method}
\end{figure}

\paragraph{Design.}
LaCQF works with any quantile backbone emitting $\hat Y^{\mathrm{lo}},\hat Y^{\mathrm{hi}}\in\mathbb{R}^{H\times V}$ and proceeds in three phases (Figure~\ref{fig:method}): (i)~\emph{calibration-aware training} of the backbone on \eqref{eq:lagrangian}, which drives its raw quantiles toward the nominal per-side levels (Theorem~\ref{thm:consistency}); (ii)~a \emph{per-cell warm start} of $(q_{\text{lo}},q_{\text{hi}})$ by split conformal on the validation split; and (iii)~\emph{online per-side updates} at deployment.

\paragraph{Asymmetric margins.}
The calibrated interval is $\hat C = [\hat Y^{\mathrm{lo}}+q_{\text{lo}},\, \hat Y^{\mathrm{hi}}+q_{\text{hi}}]$ with box projections $q_{\text{hi}}^{(t,v)}\in[\kappa_{\min}, q_{\max}]$ and $q_{\text{lo}}^{(t,v)}\in[-q_{\max}, -\kappa_{\min}]$. Moving $q_{\text{lo}}\le 0$ toward $0$ shrinks the interval from below. The default $\kappa_{\min}=0$ enforces the sign convention; $\kappa_{\min}=-0.5$ (used on some datasets) lets a margin cross zero so that an over-wide raw bound can be pulled inside; $q_{\max}=\infty$ by default.

\paragraph{Per-cell split-conformal warm start.}
After training, LaCQF computes on the validation split the score $s_i^{(t,v)} = \max\bigl(\hat Y^{\mathrm{lo},(t,v)}_i - Y_i^{(t,v)},\, Y_i^{(t,v)} - \hat Y^{\mathrm{hi},(t,v)}_i\bigr)$ of every window $i$ and cell, and sets, cell by cell, $q^{(t,v)}_{\text{hi}} = [\mathrm{quantile}_{1-\alpha}(s^{(t,v)}_{1:n_{\mathrm{cal}}})]_+$ and $q^{(t,v)}_{\text{lo}} = -q^{(t,v)}_{\text{hi}}$. Hard cells (long horizons, volatile variables) thus start with large margins. The quantile is the linearly interpolated empirical quantile, \emph{without} the $\lceil(n_{\mathrm{cal}}+1)(1-\alpha)\rceil$ finite-sample correction; with the order-statistic correction the warm start inherits the split-conformal guarantee per cell under exchangeability. Because validation windows do not overlap, each cell has only about $36$ scores, so the uncorrected warm start under-covers slightly; the online update corrects this. The validation split is used only for early stopping and for the warm start; no further split is taken (halving it changes LaCQF's EC from $0.906$ to $0.904$).

\paragraph{Per-side online update.}
At step $n$, let $\widehat{F}_{\text{lo},n} = \overline{\mathbf{1}\{Y < \hat Y^{\mathrm{lo}} + q_{\text{lo},n}\}}$ and $\widehat{F}_{\text{hi},n} = \overline{\mathbf{1}\{Y > \hat Y^{\mathrm{hi}} + q_{\text{hi},n}\}}$ be the one-sided violation fractions \emph{pooled} over the batch and all $H\!\cdot\!V$ cells. Each side is smoothed by an EMA with decay $\rho\in[0,1)$,
\begin{equation}
   \bar{F}_{s,n} = \rho\,\bar{F}_{s,n-1} + (1-\rho)\,\widehat{F}_{s,n},
   \qquad s\in\{\text{lo},\text{hi}\},
   \label{eq:ema}
\end{equation}
and each margin tensor takes a projected step,
\begin{align}
   q_{\text{lo},n+1}
    & \leftarrow \Pi_{\text{lo}}\bigl[\, q_{\text{lo},n}
   - \gamma\,(\bar{F}_{\text{lo},n} - \alpha/2)\,\mathbf{1} \,\bigr],
   \label{eq:dual-ascent}                                            \\
   q_{\text{hi},n+1}
    & \leftarrow \Pi_{\text{hi}}\bigl[\, q_{\text{hi},n}
      + \gamma\,(\bar{F}_{\text{hi},n} - \alpha/2)\,\mathbf{1} \,\bigr],
   \notag
\end{align}
with $\mathbf{1}$ the all-ones $H\times V$ tensor. A side moves outward when its violation rate exceeds $\alpha/2$ and inward when it falls below, independently of the other side. The step is a \emph{per-side scalar shift}: the per-cell profile comes from the warm start and is preserved online (up to clipping), and the online step tracks the \emph{pooled} per-side constraint rather than each cell's constraint. A shift confined to a few variables can therefore be diluted by pooling; a per-cell update is a drop-in alternative, and we compare the two in Sec.~\ref{sec:exp}. Algorithm~\ref{alg:asyshrink} summarizes one step.

\begin{algorithm}[t]
   \caption{LaCQF online calibration step}
   \label{alg:asyshrink}
   \begin{algorithmic}
      \STATE \textbf{Input:} batch $\mathcal{B}_n$; backbone $\hat f_\theta$ trained on \eqref{eq:lagrangian}; margins $q_{\text{lo}}, q_{\text{hi}}$ (warm-started); $\rho$, $\gamma$, $\alpha$.
      \STATE $(\hat Y^{\mathrm{lo}},\hat Y^{\mathrm{hi}}) \leftarrow \hat f_\theta(X)$ for $X\in\mathcal{B}_n$
      \STATE $\widehat{F}_{\text{lo}} \leftarrow \overline{\mathbf{1}\{Y < \hat Y^{\mathrm{lo}} + q_{\text{lo}}\}}$
      \STATE $\widehat{F}_{\text{hi}} \leftarrow \overline{\mathbf{1}\{Y > \hat Y^{\mathrm{hi}} + q_{\text{hi}}\}}$
      \STATE $\bar{F}_{s} \leftarrow \rho\bar{F}_{s} + (1-\rho)\widehat{F}_{s}$, \ $s\in\{\text{lo},\text{hi}\}$
      \STATE $q_{\text{lo}} \leftarrow \Pi_{\text{lo}}[\,q_{\text{lo}} - \gamma(\bar{F}_{\text{lo}} - \alpha/2)\mathbf{1}\,]$
      \STATE $q_{\text{hi}} \leftarrow \Pi_{\text{hi}}[\,q_{\text{hi}} + \gamma(\bar{F}_{\text{hi}} - \alpha/2)\mathbf{1}\,]$
      \RETURN $(q_{\text{lo}}, q_{\text{hi}})$ and $[\hat Y^{\mathrm{lo}}+q_{\text{lo}},\, \hat Y^{\mathrm{hi}}+q_{\text{hi}}]$
   \end{algorithmic}
\end{algorithm}

\paragraph{Implementation.}
In our experiments the backbone is \textsc{RevIN}~\citep{kim2022reversible} normalization, a trend/seasonal decomposition (moving-average or \textsc{fourier}, chosen per dataset), and a linear AR quantile head per component. The per-dataset settings ($\gamma\in[0.01,0.2]$, $\rho\in\{0.85,0.9\}$, $\kappa_{\min}\in\{0,-0.5\}$) are listed in the appendix.

\section{Theoretical Analysis}
\label{sec:theory}

We provide four results: the calibration program \eqref{eq:program} is solved exactly by per-side quantiles with both constraints active (Proposition~\ref{prop:program}); the Lagrangian training loss is \emph{consistent} (Theorem~\ref{thm:consistency}); online dual ascent and gradient descent on the loss are \emph{exactly} equivalent up to an explicit step-size rescaling (Theorem~\ref{thm:equiv}); and the online update inherits an ACI-type coverage-tracking bound under arbitrary shift (Theorem~\ref{thm:tracking}). Proofs are in the appendix; every closed-form claim was also checked by symbolic computation and numerical falsification on adversarial instances.

\paragraph{Standing assumptions.}
Write $G_{\text{lo}}(q) = \Pr\{S^{\mathrm{lo}} < q\}$ and $G_{\text{hi}}(q) = \Pr\{S^{\mathrm{hi}} > q\}$ for the (cell-wise or pooled) one-sided violation curves at margin $q$.
\begin{assumption}\label{ass:cont}
   (a)~\emph{Continuity}: the score distributions are continuous, and $G_{\text{lo}}$ (nondecreasing) and $G_{\text{hi}}$ (nonincreasing) are strictly monotone near the level $\alpha/2$. (b)~\emph{Bounded scores} (tracking bound only): the online scores lie in $[-M, M]$ almost surely.
\end{assumption}
Part~(a) is standard in conformal regression and fails only for atomic score distributions; part~(b) is standard in the ACI literature. We use Assumption~\ref{ass:cont}(a) through a classical fact: $J_{\text{lo}}, J_{\text{hi}}$ are convex with $\nabla J_{\text{lo}} = G_{\text{lo}} - \alpha/2$ and $\nabla J_{\text{hi}} = \alpha/2 - G_{\text{hi}}$, i.e.\ \emph{the coverage residual is the pinball gradient}.

\begin{proposition}[Solution and tightness of the calibration program]\label{prop:program}
   Under Assumption~\ref{ass:cont}(a), the program \eqref{eq:program} has the unique solution
   $q^{\star}_{\text{lo}} = G_{\text{lo}}^{-1}(\alpha/2)$, $q^{\star}_{\text{hi}} = G_{\text{hi}}^{-1}(\alpha/2)$
   (the $\alpha/2$- and $(1-\alpha/2)$-quantiles of the one-sided scores), both constraints are \emph{active} at the optimum, and the same pair is the unique minimizer of the exact penalty $J_{\text{lo}} + J_{\text{hi}}$. Consequently, any interior fixed point of the dual-ascent recursion \eqref{eq:dual-ascent} satisfies $\bar F_{\text{lo}} = \bar F_{\text{hi}} = \alpha/2$: coverage stabilises exactly at the nominal per-side level, with no slack.
\end{proposition}

\begin{theorem}[Consistency of the Lagrangian calibration loss]\label{thm:consistency}
   Consider the population version of \eqref{eq:lagrangian} as a function of the bounds $(l, u)$, with weights $\lambda_{\text{pin}}>0$, $\lambda_{\text{lo}},\lambda_{\text{up}}\ge 0$, $\lambda_{\text{cross}}\ge 0$. Under Assumption~\ref{ass:cont}(a), any stationary bounds with $u>l$ satisfy
   \begin{equation}
      G_{\text{lo}}(l) = \frac{\lambda_{\text{pin}}\,\alpha/2 + (\lambda_{\text{lo}}+\lambda_{\text{up}})/2}{\lambda_{\text{pin}} + (2/\alpha)\,\lambda_{\text{lo}}},
      \label{eq:tilt}
   \end{equation}
   and symmetrically for $G_{\text{hi}}(u)$ with $\lambda_{\text{up}}$ in the denominator. In particular, for \emph{equal side weights} $\lambda_{\text{lo}}=\lambda_{\text{up}}$ both levels equal $\alpha/2$ \emph{exactly}, for every $\lambda_{\text{pin}}>0$ and $\lambda_{\text{lo}}\ge 0$: all loss components share the same minimizer, the nominal quantile pair. Moreover, $2/\alpha$ is the \emph{unique} miss weight with this property.
\end{theorem}

Practically: consistency is weight-invariant on the equal-side-weight axis (no tuning of the weights against each other), matching the flat sensitivity in the loss ablation; and \eqref{eq:tilt} \emph{quantitatively predicts} the ablation's failure mode: zeroing one side ($\lambda_{\text{lo}}=0$) tilts that side's level to $\alpha/2+\lambda_{\text{up}}/(2\lambda_{\text{pin}})=0.10$, predicting total coverage $\approx 0.87$, consistent with the observed drop to $\approx 0.88$ in our loss-weight ablation. The statement concerns the unconstrained bounds; a finite-capacity backbone reaches these targets only up to its approximation error.

\begin{theorem}[Exact mechanism equivalence]\label{thm:equiv}
   Fix equal side weights $\lambda_{\text{lo}}=\lambda_{\text{up}}=\lambda_{\text{cal}}$ and let $\kappa = \lambda_{\text{pin}} + 2\lambda_{\text{cal}}/\alpha$. For any margin state and any batch, the gradient of the Lagrangian loss \eqref{eq:lagrangian} with respect to each margin is \emph{exactly proportional} to the dual-ascent residual:
   \[
      \nabla_{q_{\text{lo}}}\mathcal{L}_n = \kappa\,\bigl(\widehat F_{\text{lo},n} - \tfrac{\alpha}{2}\bigr),\qquad
      \nabla_{q_{\text{hi}}}\mathcal{L}_n = -\kappa\,\bigl(\widehat F_{\text{hi},n} - \tfrac{\alpha}{2}\bigr),
   \]
   whenever the crossing penalty is inactive. Consequently, Mechanism B (gradient descent on $\mathcal{L}_n$ in $q$ with step $\eta$) and Mechanism A (dual ascent \eqref{eq:dual-ascent} with step $\gamma = \kappa\eta$) generate \emph{identical iterates} from the same initial state, the same data stream, and the same EMA filter (not only in a small-step limit), and share the same fixed-point set for any positive steps.
\end{theorem}

Theorem~\ref{thm:equiv} differs from the reading of \textsc{Aci} as online gradient descent on the pinball loss of the deployed radius~\citep{angelopoulos2023conformal}: it ties the online step to the \emph{training} loss of the backbone, with the explicit constant $\kappa$, and together with Theorem~\ref{thm:consistency} shows that both target the same per-side quantiles only at the miss weight $2/\alpha$.

\begin{corollary}[\textsc{Aci} as a degenerate special case]\label{cor:aci}
   Let $H=V=1$, $\rho=0$, and couple the margins symmetrically ($q_{\text{hi}}=-q_{\text{lo}}=\sigma$, the two updates averaged). Then \eqref{eq:dual-ascent} collapses to the \textsc{Aci} radius recursion $\sigma_{n+1} = \sigma_n + \tfrac{\gamma}{2}(\mathrm{err}_n-\alpha)$, $\mathrm{err}_n=\mathbf{1}\{Y_n\notin\hat C_n\}$, whenever the projection is inactive: \textsc{Aci} is the symmetric, scalar, unsmoothed limit of LaCQF.
\end{corollary}

\begin{theorem}[Coverage tracking, after \citealt{gibbs2021adaptive}]\label{thm:tracking}
   Consider the upper-side recursion $\delta_{n+1} = \delta_n + \gamma(\bar F_n - \alpha/2)$ with EMA \eqref{eq:ema} on an \emph{arbitrary} data sequence (no exchangeability or stationarity); the lower side is symmetric. (a)~Without projection, for every $T\ge 1$,
   \[
      \Bigl|\frac{1}{T}\sum_{n=1}^{T} \widehat F_{\text{hi},n} - \frac{\alpha}{2}\Bigr|
      \;\le\; \frac{|\delta_{T+1}-\delta_1|}{\gamma\,T} \;+\; \frac{\rho}{(1-\rho)\,T},
   \]
   and under Assumption~\ref{ass:cont}(b) $|\delta_n| \le M + \gamma\bigl(1 + \tfrac{\rho}{1-\rho}\bigr)$, so the rate is $O\bigl(1/(\gamma T)\bigr)$. (b)~For the deployed projected recursion, the one-sided bound $\frac{1}{T}\sum_{n} \widehat F_{\text{hi},n} \le \frac{\alpha}{2} + \frac{|\delta_{T+1}-\delta_1|}{\gamma T} + \frac{\rho}{(1-\rho)T}$ holds, which guards against under-coverage; the two-sided bound of (a) holds whenever the projection is inactive.
\end{theorem}
The telescoping step is the argument of \citet[Prop.~4.1]{gibbs2021adaptive}; our additions are the EMA term and the one-sided statement for the projected update. Projection matters: at $q_{\text{hi}}=\kappa_{\min}$ with $\bar F_{\text{hi}}<\alpha/2$ it can hold the margin in place, so over-coverage need not vanish. The bound concerns long-run average coverage, not local coverage.

\paragraph{Discussion.}
Training loss, warm start, and online update discretize \emph{one} constrained program and target the same nominal per-side quantile pair. By Theorem~\ref{thm:equiv}, calibration can be deployed either as an online layer or as a differentiable loss, and the constraint view admits extensions such as augmented Lagrangians or multiplier decay.

\section{Experiments}
\label{sec:exp}

\paragraph{Setup.}
We use eight multivariate benchmarks with $7$--$862$ variables (ETTh1/h2/m1/m2~\citep{zhou2021informer}, JenaClimate~\citep{jena2023climate}, Electricity, Traffic, Solar~\citep{lai2018modeling}), six backbones (AR, GAR, LSTM, \textsc{DLinear}, \textsc{iTransformer}, \textsc{PatchTST}), and three calibration arms: no calibration (NC), split conformal (\textsc{SC}), and \textsc{Aci}. Lookback $L=336$, horizon $H=96$ unless stated, batch size $32$, $500$ AdamW steps (learning rate $10^{-3}$, StepLR) with early stopping on validation, $\alpha=0.1$, and a standard scaler fitted on train and validation only. Metrics are empirical coverage (EC, target $0.90$), calibration error (CE), mean interval width (MPIW), and Winkler score (WS) at $90\%$. The backbone$\times$arm grid (Table~\ref{tab:main}) uses seed $2026$; the backbone-controlled comparison (Table~\ref{tab:controlled}) uses seeds $\{2026,2027,2028\}$ on all eight datasets.

\begin{table}[t]
   \scriptsize
   \centering
   \caption{Backbone$\times$calibration grid, averaged over the eight benchmarks (seed $2026$). LaCQF here is a different forecaster (our backbone), so this table compares systems; Table~\ref{tab:controlled} isolates the calibration rule. $^\dagger$GAR without calibration produces crossed bounds (negative width), so its interval metrics are invalid; GAR and LSTM without calibration collapse to near-constant forecasts.}
   \label{tab:main}
   \begin{tabularx}{\columnwidth}{@{}lc*{4}{Y}@{}}
      \toprule
      Model              & Calib. & \textsc{EC}$\rightarrow$0.9 & \textsc{CE}$\downarrow$ & \textsc{MPIW}$\downarrow$ & \textsc{WS}$\downarrow$ \\
      \midrule
      AR                    & NC         & 0.882                       & 0.0257                  & 1.446                     & 2.217                   \\
      AR                    & SC         & 0.830                       & 0.0346                  & 1.369                     & 2.272                   \\
      AR                    & ACI        & 0.820                       & 0.0385                  & 1.358                     & 2.340                   \\
      GAR                   & NC         & 0.020$^\dagger$             & 0.4686$^\dagger$        & $-$0.033$^\dagger$        & 6.572$^\dagger$         \\
      GAR                   & SC         & 0.841                       & 0.0400                  & 1.294                     & 2.561                   \\
      GAR                   & ACI        & 0.848                       & 0.0370                  & 1.308                     & 2.512                   \\
      LSTM                  & NC         & 0.573                       & 0.1513                  & 0.844                     & 5.562                   \\
      LSTM                  & SC         & 0.843                       & 0.0555                  & 2.118                     & 3.659                   \\
      LSTM                  & ACI        & 0.846                       & 0.0545                  & 2.121                     & 3.597                   \\
      DLinear               & NC         & 0.886                       & 0.0227                  & 1.424                     & 2.296                   \\
      DLinear               & SC         & 0.828                       & 0.0372                  & 1.307                     & 2.291                   \\
      DLinear               & ACI        & 0.817                       & 0.0421                  & 1.297                     & 2.352                   \\
      iTransformer          & NC         & 0.822                       & 0.0548                  & 1.190                     & 2.446                   \\
      iTransformer          & SC         & 0.840                       & 0.0486                  & 1.363                     & 2.289                   \\
      iTransformer          & ACI        & 0.842                       & 0.0450                  & 1.365                     & 2.292                   \\
      PatchTST              & NC         & 0.865                       & 0.0160                  & 1.371                     & \textbf{2.002}          \\
      PatchTST              & SC         & 0.867                       & 0.0188                  & 1.426                     & 2.094                   \\
      PatchTST              & ACI        & 0.863                       & 0.0206                  & 1.420                     & 2.111                   \\
      \midrule
      \textbf{LaCQF (ours)} & ---        & \textbf{0.899}              & \textbf{0.0067}         & 1.504                     & 2.136                   \\
      \bottomrule
   \end{tabularx}
\end{table}

\begin{figure}[t]
   \centering
   \includegraphics[width=\columnwidth]{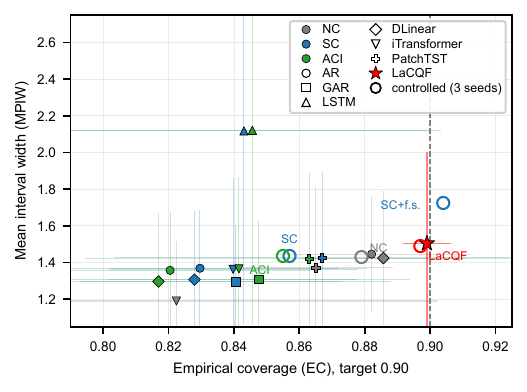}
   \caption{Coverage versus width. Filled markers: one backbone$\times$arm pair of Table~\ref{tab:main}, averaged over the eight datasets (collapsed GAR-NC and LSTM-NC omitted); bars show the s.d.\ across datasets. Open circles: the backbone-controlled arms of Table~\ref{tab:controlled}, including SC with the finite-sample correction (SC+f.s.).}
   \label{fig:frontier}
\end{figure}

\paragraph{System-level comparison.}
Table~\ref{tab:main} compares forecasting systems. LaCQF has the coverage closest to the target ($0.899$) and the smallest CE ($0.0067$); per dataset its EC lies in $[0.887, 0.908]$, with ETTh2 farthest below nominal. Its intervals are wider than most SC/ACI rows and its WS ($2.136$) is above that of PatchTST without calibration ($2.002$) and with SC ($2.094$), which under-cover ($0.865$, $0.867$). Because coverage differs across rows, this table does not show sharper intervals; Figure~\ref{fig:frontier} places each backbone$\times$arm pair in the coverage--width plane, and Table~\ref{tab:datasets} gives LaCQF per dataset.

\begin{table}[t]
   \centering
   \small
   \caption{LaCQF per dataset (seed $2026$). EC lies in $[0.887,0.908]$; ETTh2 is farthest below the $0.90$ target.}
   \label{tab:datasets}
   \setlength{\tabcolsep}{3pt}
   \begin{tabularx}{\columnwidth}{@{}l*{4}{Y}@{}}
      \toprule
      Dataset     & \textsc{EC}$\rightarrow$0.9 & \textsc{CE}$\downarrow$ & \textsc{MPIW}$\downarrow$ & \textsc{WS}$\downarrow$ \\
      \midrule
      ETTh1       & 0.907 & 0.0048 & 2.148 & 2.698 \\
      ETTh2       & 0.887 & 0.0136 & 1.252 & 1.779 \\
      ETTm1       & 0.908 & 0.0059 & 1.994 & 2.562 \\
      ETTm2       & 0.900 & 0.0009 & 0.976 & 1.333 \\
      JenaClimate & 0.902 & 0.0017 & 2.117 & 2.820 \\
      Electricity & 0.900 & 0.0060 & 1.128 & 1.632 \\
      Traffic     & 0.894 & 0.0024 & 1.350 & 2.195 \\
      Solar       & 0.893 & 0.0183 & 1.071 & 2.067 \\
      \bottomrule
   \end{tabularx}
\end{table}

\paragraph{Backbone-controlled comparison.}
To isolate the calibration rule, we train one LaCQF backbone (\textsc{RevIN}, decomposition, linear AR quantile head) per dataset and seed, and deploy the \emph{same weights} under each arm (Table~\ref{tab:controlled}). Only the per-side online rule reaches near-nominal coverage, and it has the best WS. Its MPIW is larger than that of NC/SC/ACI, which under-cover; at matched coverage the picture reverses: SC with the finite-sample correction reaches EC $0.904$ but needs MPIW $1.725$ versus LaCQF's $1.490$. Static per-side (signed-score) conformal quantiles, the asymmetric component on which Conformal PID builds, reach EC $0.846$ and WS $2.423$, so per-side asymmetry alone does not explain the gain; the online correction does. With the same backbone on PatchTST, SC/ACI/LaCQF give EC $0.867/0.865/0.911$ and WS $2.15/2.15/2.07$.

\begin{table}[t]
   \centering
   \small
   \caption{Backbone-controlled comparison: identical trained weights under each arm; eight datasets, mean over three seeds (EC $\pm$ s.d.; s.d.\ of WS $\le 0.012$). SC and ACI use no finite-sample correction; ``+f.s.'' adds the $\lceil(n+1)(1-\alpha)\rceil$ order statistic. ``Per-side static'': fixed signed-score conformal quantiles per side.}
   \label{tab:controlled}
   \setlength{\tabcolsep}{3pt}
   \begin{tabularx}{\columnwidth}{@{}l*{4}{Y}@{}}
      \toprule
      Arm & \textsc{EC}$\rightarrow$0.9 & \textsc{CE}$\downarrow$ & \textsc{MPIW}$\downarrow$ & \textsc{WS}$\downarrow$ \\
      \midrule
      NC                 & .879$\pm$.002 & .017 & 1.430 & 2.149 \\
      SC                 & .857$\pm$.003 & .028 & 1.436 & 2.226 \\
      ACI                & .855$\pm$.003 & .029 & 1.436 & 2.233 \\
      SC+f.s.            & .904          & --   & 1.725 & 2.293 \\
      Per-side static    & .846          & --   & --    & 2.423 \\
      \textbf{LaCQF}     & \textbf{.897$\pm$.002} & \textbf{.007} & 1.490 & \textbf{2.132} \\
      \bottomrule
   \end{tabularx}
\end{table}

\paragraph{Why SC and ACI under-cover.}
SC uses the per-cell score $\max(\hat Y^{\mathrm{lo}}-Y,\,Y-\hat Y^{\mathrm{hi}})$ and its empirical $(1-\alpha)$-quantile without finite-sample correction. With non-overlapping windows each cell has about $36$ validation scores, so SC under-covers at every horizon (EC $0.85/0.87/0.84/0.83$ for $h\in$ 1--8/9--24/25--48/49--96); validation--test drift is small (ETTh1 Kolmogorov--Smirnov statistic $0.07$). ACI runs $\sigma\leftarrow\mathrm{clip}(\sigma+0.01(\mathrm{err}-\alpha),0.01,100)$ on the interval $[\hat Y^{\mathrm{lo}}-\sigma,\hat Y^{\mathrm{hi}}+\sigma]$, where $\mathrm{err}$ is the fraction of missed cells in a window; $\sigma$ is updated only after the window is scored and windows do not overlap, so no test label is used early. Over about $36$ test windows, step $0.01$ barely moves $\sigma$, so ACI $\approx$ SC. LaCQF starts from the same warm start but corrects it online from $H\!\cdot\!V$ pooled indicators per side.

\paragraph{Horizon and dimension.}
Table~\ref{tab:horizon} sweeps the horizon. At $H=8$ LaCQF and SC are tied; the WS advantage grows with $H$ (ETTh1: $4.98$ vs.\ $7.46$ at $H=720$). It also grows with dimension: at matched coverage (SC at $\alpha^{*}=0.02$ to reach EC $\ge 0.89$), LaCQF's MPIW is $1.13$ vs.\ $1.45$ on Electricity ($321$ variables) and $1.35$ vs.\ $1.83$ on Traffic ($862$), while the two tie on ETTm2 and JenaClimate. Our claim is therefore a better coverage--Winkler trade-off that widens with $H$ and $V$, not uniformly narrower intervals.

\begin{table}[t]
   \centering
   \small
   \caption{Winkler score (LaCQF / SC) versus forecast horizon $H$.}
   \label{tab:horizon}
   \setlength{\tabcolsep}{3pt}
   \begin{tabularx}{\columnwidth}{@{}l*{4}{Y}@{}}
      \toprule
      Dataset & $H=8$ & $H=96$ & $H=336$ & $H=720$ \\
      \midrule
      ETTh1       & 2.26/2.25 & 2.70/2.74 & 3.30/3.70 & 4.98/7.46 \\
      JenaClimate & 1.60/1.58 & 2.86/2.88 & 3.73/3.90 & 3.89/4.49 \\
      \bottomrule
   \end{tabularx}
\end{table}

\paragraph{Pooled versus per-cell updates, and injected drift.}
Each cell contributes one binary miss indicator per window, so a per-cell update is noisy; pooling uses all $H\!\cdot\!V$ indicators per side. Table~\ref{tab:granularity} (top) shows that the update granularity changes little; per-variable and per-cell updates help slightly on JenaClimate, where shifts are variable-specific. Under injected drift (bottom) the pooled rule still acts per side: a one-sided upward shift moves almost only $q_{\text{hi}}$, a downward level shift moves $q_{\text{lo}}$ inward and $q_{\text{hi}}$ slightly down, and a variance increase widens both sides equally, while frozen SC loses coverage.

\begin{table}[t]
   \centering
   \small
   \caption{Top: EC/WS of LaCQF under different update granularities. Bottom: margin shifts and EC under injected drift.}
   \label{tab:granularity}
   \setlength{\tabcolsep}{3pt}
   \begin{tabularx}{\columnwidth}{@{}l*{3}{Y}@{}}
      \toprule
      Update        & ETTh1 EC/WS & JenaClimate EC/WS & \\
      \midrule
      pooled (default) & .911/2.738 & .903/2.847 & \\
      per horizon      & .911/2.740 & .903/2.847 & \\
      per variable     & .910/2.743 & .913/2.840 & \\
      per cell         & .910/2.743 & .916/2.828 & \\
      \midrule
      Injected drift   & $\Delta q_{\text{lo}}$ & $\Delta q_{\text{hi}}$ & EC (LaCQF/SC) \\
      \midrule
      upward one-sided & $-0.06$ & $+0.60$ & .902/.701 \\
      downward level   & $+0.57$ & $-0.10$ & .903/.724 \\
      variance         & $+0.51$ & $+0.51$ & -- \\
      \bottomrule
   \end{tabularx}
\end{table}

\paragraph{Checking Theorem~\ref{thm:consistency}: loss weights.}
Table~\ref{tab:loss} perturbs one weight at a time around the default $(\lambda_{\text{pin}},\lambda_{\text{lo}},\lambda_{\text{up}},\lambda_{\text{cross}})=(1.0,0.1,0.1,0.05)$. Every perturbation that keeps equal side weights, including $\lambda_{\text{pin}}=0$, leaves EC at $0.899$ and CE at $0.007$, as the weight invariance of Theorem~\ref{thm:consistency} predicts. Every unequal-side perturbation tilts coverage down to $0.881$--$0.889$; for $\lambda_{\text{lo}}=0$, the tilted-level formula \eqref{eq:tilt} predicts EC $\approx 0.87$ and we observe $0.886$. Removing the crossing penalty leaves EC unchanged but admits occasional quantile crossings.

\begin{table}[t]
   \centering
   \small
   \caption{Loss-weight ablation (eight-dataset mean, seed $2026$). Each row changes one weight from the default; upper block: equal side weights, lower block: unequal side weights.}
   \label{tab:loss}
   \setlength{\tabcolsep}{3pt}
   \begin{tabularx}{\columnwidth}{@{}l*{4}{Y}@{}}
      \toprule
      Setting & \textsc{EC}$\rightarrow$0.9 & \textsc{CE}$\downarrow$ & \textsc{MPIW}$\downarrow$ & \textsc{WS}$\downarrow$ \\
      \midrule
      default                        & 0.899 & 0.007 & 1.504 & 2.136 \\
      $\lambda_{\text{pin}}=0$       & 0.899 & 0.007 & 1.503 & 2.136 \\
      $\lambda_{\text{pin}}=2$       & 0.899 & 0.007 & 1.503 & 2.135 \\
      $\lambda_{\text{cross}}=0$     & 0.899 & 0.007 & 1.504 & 2.136 \\
      $\lambda_{\text{cross}}=0.2$   & 0.899 & 0.007 & 1.504 & 2.135 \\
      \midrule
      $\lambda_{\text{lo}}=0$        & 0.886 & 0.007 & 1.489 & 2.189 \\
      $\lambda_{\text{lo}}=0.5$      & 0.885 & 0.030 & 1.454 & 2.207 \\
      $\lambda_{\text{up}}=0$        & 0.889 & 0.025 & 1.463 & 2.185 \\
      $\lambda_{\text{up}}=0.5$      & 0.881 & 0.009 & 1.481 & 2.214 \\
      \bottomrule
   \end{tabularx}
\end{table}

\paragraph{Checking Theorem~\ref{thm:equiv}: initialization.}
The theorem implies that the online dynamics are attracted to the fixed points of Proposition~\ref{prop:program} regardless of the starting margins. Table~\ref{tab:mech} runs Mechanism A (frozen margins, split-conformal warm start) and Mechanism B (learnable margins, whose initial tensor differs systematically) with the same online rule. Coverage agrees within $1.2$ points and MPIW within $6\%$ on every dataset (paired $t$-tests $p>0.4$), although the margin tensors themselves can differ (up to $5.36$ per cell on Traffic, where the pooled constraint leaves the per-cell profile free). The equivalence therefore holds in outcome space, and LaCQF can run with frozen or learnable margins interchangeably.

\begin{table}[t]
   \centering
   \small
   \caption{Mechanism A (frozen margins) vs.\ B (learnable margins), seed $2026$; $\max|\Delta q|$ is the largest per-cell gap between the two margin tensors.}
   \label{tab:mech}
   \setlength{\tabcolsep}{2pt}
   \begin{tabularx}{\columnwidth}{@{}l*{5}{Y}@{}}
      \toprule
      & \multicolumn{2}{c}{\textsc{EC}} & \multicolumn{2}{c}{\textsc{MPIW}} & \\
      \cmidrule(lr){2-3}\cmidrule(lr){4-5}
      Dataset & A & B & A & B & $\max|\Delta q|$ \\
      \midrule
      ETTh1       & .913 & .907 & 2.20 & 2.15 & 0.34 \\
      ETTh2       & .899 & .887 & 1.32 & 1.25 & 0.24 \\
      ETTm1       & .909 & .908 & 2.01 & 1.99 & 0.42 \\
      ETTm2       & .902 & .900 & 1.00 & 0.98 & 0.19 \\
      Jena        & .904 & .902 & 2.25 & 2.12 & 0.91 \\
      Electricity & .906 & .901 & 1.17 & 1.13 & 1.60 \\
      Traffic     & .902 & .894 & 1.42 & 1.35 & 5.36 \\
      Solar       & .896 & .893 & 1.09 & 1.07 & 0.20 \\
      \bottomrule
   \end{tabularx}
\end{table}

\paragraph{Sensitivity to $\gamma$ and $\rho$.}
A $6\times 6$ grid over $\gamma\in\{0.01,\dots,0.5\}$ and $\rho\in\{0.5,\dots,0.99\}$ keeps mean EC within $[0.898, 0.911]$ over all $36$ settings, drifting toward mild over-coverage only at the largest $\gamma$ and $\rho$. Small $\rho$ responds quickly but is noisy, and large $\rho$ lags regime changes, the trade-off expressed by the $\rho/((1-\rho)T)$ term of Theorem~\ref{thm:tracking}. The same monotone pattern holds on every dataset, and replacing the moving-average decomposition by an EMA or Fourier variant changes EC by at most $0.02$.

\begin{figure}[t]
   \centering
   \includegraphics[width=\columnwidth]{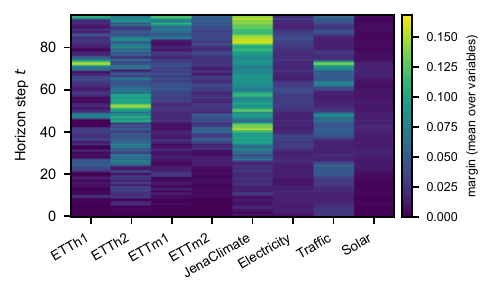}
   \caption{Warm-started per-cell margins $q_{\text{hi}}^{(t,v)}$, averaged over variables, for each horizon step $t$ and dataset (seed $2026$).}
   \label{fig:q}
\end{figure}

\paragraph{Per-cell margins and temporal stability.}
Figure~\ref{fig:q} shows the warm-started margins per horizon and dataset. They are not uniform: they vary with the horizon, peak at different steps on different datasets, and are largest on JenaClimate (mean $|q|\approx 0.076$) and smallest on Solar. This is the cell-level difficulty that a single scalar such as SC's or ACI's must average away. Online, $q_{\text{lo}}<0$ and $q_{\text{hi}}>0$ hold on every test window, and $q_{\text{lo}}$ lifts toward $0$ whenever its side is over-covered. Over sliding test windows, LaCQF's per-window coverage averages $0.892$ (mean within-dataset s.d.\ $0.074$), and its cumulative coverage stays within $[0.889, 0.919]$. Further details are in the appendix.

\section{Limitations and Conclusion}
\label{sec:discussion}

\paragraph{Limitations.}
(i)~The step size $\gamma$ is tuned per dataset, although a wide range is robust; ACI uses a fixed step $0.01$. (ii)~On short horizons ($H\le 8$) LaCQF and SC/ACI perform alike (Table~\ref{tab:horizon}). (iii)~The online update is pooled per side, with the per-cell profile from the warm start; shifts confined to a few variables can be diluted, and all guarantees are marginal rather than per cell. (iv)~For the deployed projected update, Theorem~\ref{thm:tracking} protects only against under-coverage. (v)~We compare against the static per-side component of Conformal PID but not against full Conformal PID (integrator and scorecaster) or EQCI~\citep{wu2025eqci}.

\paragraph{Conclusion.}
Treating coverage as two one-sided constraints yields, from one program, a consistent training loss, a per-cell warm start, and a per-side online update that is exactly gradient descent on that loss. On identical backbone weights this gives near-nominal coverage and the best Winkler score, with gains that grow with horizon and dimension. Extending the pooled update toward conditional, per-cell guarantees is the natural next step.

\section*{Acknowledgments}
This work was supported by the Natural Science Foundation of Xiamen (No.~3502Z202673032), the Digital Fujian Institute of Big Data Modeling and Intelligent Computing (No.~BMIC202604), and the Marie Sk\l{}odowska-Curie Postdoctoral Individual Fellowship (Grant No.~101154277).

\bibliography{aaai2027}

\begin{thebibliography}{31}
\providecommand{\natexlab}[1]{#1}

\bibitem[{Achiam et~al.(2017)Achiam, Held, Tamar, and
  Abbeel}]{achiam2017constrained}
Achiam, J.; Held, D.; Tamar, A.; and Abbeel, P. 2017.
\newblock Constrained Policy Optimization.
\newblock In \emph{International Conference on Machine Learning}, volume~70,
  22--31.

\bibitem[{Angelopoulos et~al.(2024)Angelopoulos, Bates, Fisch, Lei, and
  Schuster}]{angelopoulos2024crc}
Angelopoulos, A.~N.; Bates, S.; Fisch, A.; Lei, L.; and Schuster, T. 2024.
\newblock Conformal Risk Control.
\newblock In \emph{International Conference on Learning Representations}.

\bibitem[{Angelopoulos, Cand\`es, and
  Tibshirani(2023)}]{angelopoulos2023conformal}
Angelopoulos, A.~N.; Cand\`es, E.~J.; and Tibshirani, R.~J. 2023.
\newblock Conformal {PID} Control for Time Series Prediction.
\newblock In \emph{Advances in Neural Information Processing Systems},
  volume~36, 23047--23074.

\bibitem[{Barber et~al.(2023)Barber, Cand\`es, Ramdas, and
  Tibshirani}]{barber2023}
Barber, R.~F.; Cand\`es, E.~J.; Ramdas, A.; and Tibshirani, R.~J. 2023.
\newblock Conformal prediction beyond exchangeability.
\newblock \emph{Annals of Statistics}, 51(2): 816--845.

\bibitem[{Cortes and Vapnik(1995)}]{cortes1995support}
Cortes, C.; and Vapnik, V. 1995.
\newblock Support-vector networks.
\newblock \emph{Machine Learning}, 20(3): 273--297.

\bibitem[{Gibbs and Cand\`es(2021)}]{gibbs2021adaptive}
Gibbs, I.; and Cand\`es, E.~J. 2021.
\newblock Adaptive conformal inference under distribution shift.
\newblock In \emph{Advances in Neural Information Processing Systems},
  volume~34, 1660--1672.

\bibitem[{Gneiting and Raftery(2007)}]{gneiting2007strict}
Gneiting, T.; and Raftery, A.~E. 2007.
\newblock Strictly proper scoring rules, prediction, and estimation.
\newblock \emph{Journal of the American Statistical Association}, 102(477):
  359--378.

\bibitem[{Kim et~al.(2022)Kim, Kim, Tae, Park, Choi, and
  Choo}]{kim2022reversible}
Kim, T.; Kim, J.; Tae, Y.; Park, C.; Choi, J.-H.; and Choo, J. 2022.
\newblock Reversible Instance Normalization for Accurate Time Series
  Forecasting against Distribution Shift.
\newblock In \emph{International Conference on Learning Representations}.

\bibitem[{Koenker and Bassett(1978)}]{koenker1978regression}
Koenker, R.; and Bassett, G. 1978.
\newblock Regression quantiles.
\newblock \emph{Econometrica}, 46(1): 33--50.

\bibitem[{Lai et~al.(2018)Lai, Chang, Yang, and Liu}]{lai2018modeling}
Lai, G.; Chang, W.-C.; Yang, Y.; and Liu, H. 2018.
\newblock Modeling Long- and Short-Term Temporal Patterns with Deep Neural
  Networks.
\newblock In \emph{Proceedings of the 41st International {ACM} {SIGIR}
  Conference on Research and Development in Information Retrieval}, 95--104.

\bibitem[{Lei et~al.(2018)Lei, G'Sell, Rinaldo, Tibshirani, and
  Wasserman}]{lei2018distribution}
Lei, J.; G'Sell, M.; Rinaldo, A.; Tibshirani, R.~J.; and Wasserman, L. 2018.
\newblock Distribution-free predictive inference for regression.
\newblock \emph{Journal of the American Statistical Association}, 113(523):
  1094--1111.

\bibitem[{Liu et~al.(2024)Liu, Hu, Zhang, Wu, Wang, Ma, and
  Long}]{liu2024itransformer}
Liu, Y.; Hu, T.; Zhang, H.; Wu, H.; Wang, S.; Ma, L.; and Long, M. 2024.
\newblock iTransformer: Inverted Transformers Are Effective for Time Series
  Forecasting.
\newblock In \emph{International Conference on Learning Representations}.

\bibitem[{Madry et~al.(2018)Madry, Makelov, Schmidt, Tsipras, and
  Vladu}]{madry2018towards}
Madry, A.; Makelov, A.; Schmidt, L.; Tsipras, D.; and Vladu, A. 2018.
\newblock Towards Deep Learning Models Resistant to Adversarial Attacks.
\newblock In \emph{International Conference on Learning Representations}.

\bibitem[{{Max Planck Institute for Biogeochemistry}(2023)}]{jena2023climate}
{Max Planck Institute for Biogeochemistry}. 2023.
\newblock Weather Station Data, Jena (Beutenberg).
\newblock \url{https://www.bgc-jena.mpg.de/wetter/}.

\bibitem[{Nedi{\'c} and Ozdaglar(2009)}]{nedic2009subgradient}
Nedi{\'c}, A.; and Ozdaglar, A. 2009.
\newblock Subgradient methods for saddle-point problems.
\newblock \emph{Journal of Optimization Theory and Applications}, 142(1):
  205--228.

\bibitem[{Nie et~al.(2023)Nie, Nguyen, Sinthong, and
  Kalagnanam}]{nie2023patchtst}
Nie, Y.; Nguyen, N.~H.; Sinthong, P.; and Kalagnanam, J. 2023.
\newblock A Time Series is Worth 64 Words: Long-term Forecasting with
  Transformers.
\newblock In \emph{International Conference on Learning Representations}.

\bibitem[{Papadopoulos et~al.(2002)Papadopoulos, Proedrou, Vovk, and
  Gammerman}]{papadopoulos2002inductive}
Papadopoulos, H.; Proedrou, K.; Vovk, V.; and Gammerman, A. 2002.
\newblock Inductive Confidence Machines for Regression.
\newblock In \emph{European Conference on Machine Learning}, 345--356.

\bibitem[{Rockafellar and Uryasev(2000)}]{rockafellar2000optimization}
Rockafellar, R.~T.; and Uryasev, S. 2000.
\newblock Optimization of conditional value-at-risk.
\newblock \emph{Journal of Risk}, 2(3): 21--41.

\bibitem[{Romano, Patterson, and Cand\`es(2019)}]{romano2019conformalized}
Romano, Y.; Patterson, E.; and Cand\`es, E.~J. 2019.
\newblock Conformalized quantile regression.
\newblock In \emph{Advances in Neural Information Processing Systems},
  volume~32, 3538--3548.

\bibitem[{Sesia and Cand\`es(2020)}]{sesia2020comparison}
Sesia, M.; and Cand\`es, E.~J. 2020.
\newblock A comparison of some conformal quantile regression methods.
\newblock \emph{Stat}, 9(1): e261.

\bibitem[{Shafer and Vovk(2008)}]{shafer2008tutorial}
Shafer, G.; and Vovk, V. 2008.
\newblock A tutorial on conformal prediction.
\newblock \emph{Journal of Machine Learning Research}, 9: 371--421.

\bibitem[{Stankevi{\v{c}}i{\=u}t{\.e}, Alaa, and van~der
  Schaar(2021)}]{stankeviciute2021}
Stankevi{\v{c}}i{\=u}t{\.e}, K.; Alaa, A.~M.; and van~der Schaar, M. 2021.
\newblock Conformal Time-Series Forecasting.
\newblock In \emph{Advances in Neural Information Processing Systems},
  volume~34, 6216--6228.

\bibitem[{Sun and Yu(2024)}]{sun2024copula}
Sun, S.~H.; and Yu, R. 2024.
\newblock Copula Conformal Prediction for Multi-step Time Series Prediction.
\newblock In \emph{International Conference on Learning Representations}.

\bibitem[{Tessler, Mankowitz, and Mannor(2019)}]{tessler2019reward}
Tessler, C.; Mankowitz, D.~J.; and Mannor, S. 2019.
\newblock Reward Constrained Policy Optimization.
\newblock In \emph{International Conference on Learning Representations}.

\bibitem[{Vovk, Gammerman, and Shafer(2005)}]{vovk2005algorithmic}
Vovk, V.; Gammerman, A.; and Shafer, G. 2005.
\newblock \emph{Algorithmic Learning in a Random World}.
\newblock Springer.

\bibitem[{Wu et~al.(2025)Wu, Hu, Bao, Xia, and Zou}]{wu2025eqci}
Wu, J.; Hu, D.; Bao, Y.; Xia, S.-T.; and Zou, C. 2025.
\newblock Error-quantified Conformal Inference for Time Series.
\newblock In \emph{International Conference on Learning Representations}.

\bibitem[{Xu and Xie(2021)}]{xu2021conformal}
Xu, C.; and Xie, Y. 2021.
\newblock Conformal prediction interval for dynamic time-series.
\newblock In \emph{International Conference on Machine Learning}, volume 139,
  11559--11569.

\bibitem[{Xu and Xie(2023)}]{xu2023sequential}
Xu, C.; and Xie, Y. 2023.
\newblock Sequential Predictive Conformal Inference for Time Series.
\newblock In \emph{International Conference on Machine Learning}, volume 202,
  38707--38727.

\bibitem[{Zaffran et~al.(2022)Zaffran, F\'eron, Goude, Josse, and
  Dieuleveut}]{zaffran2022adaptive}
Zaffran, M.; F\'eron, O.; Goude, Y.; Josse, J.; and Dieuleveut, A. 2022.
\newblock Adaptive conformal predictions for time series.
\newblock In \emph{International Conference on Machine Learning}, volume 162,
  25834--25866.

\bibitem[{Zeng et~al.(2023)Zeng, Chen, Zhang, and Xu}]{zeng2023dlinear}
Zeng, A.; Chen, M.; Zhang, L.; and Xu, Q. 2023.
\newblock Are Transformers Effective for Time Series Forecasting?
\newblock In \emph{AAAI Conference on Artificial Intelligence}, volume~37,
  11121--11128.

\bibitem[{Zhou et~al.(2021)Zhou, Zhang, Peng, Zhang, Li, Xiong, and
  Zhang}]{zhou2021informer}
Zhou, H.; Zhang, S.; Peng, J.; Zhang, S.; Li, J.; Xiong, H.; and Zhang, W.
  2021.
\newblock Informer: Beyond Efficient Transformer for Long Sequence Time-Series
  Forecasting.
\newblock In \emph{Proceedings of the AAAI Conference on Artificial
  Intelligence}, volume~35, 11106--11115.

\end{thebibliography}

\clearpage
\renewcommand{\theproposition}{A\arabic{proposition}}\renewcommand{\thelemma}{A\arabic{lemma}}\renewcommand{\theremark}{A\arabic{remark}}

\appendix

\section{Proofs of Theoretical Results}
\label{app:proofs}

Throughout, $\rho_\tau(r) = \max\{\tau r, (\tau-1) r\}$ denotes the pinball loss, and $G_{\text{lo}}, G_{\text{hi}}$ the one-sided violation curves of the Standing Assumptions. All arguments are elementary; every closed-form identity below has additionally been verified symbolically (SymPy) and every inequality tested on random and adversarial instances.

\begin{lemma}[Coverage residual is the pinball gradient]\label{lem:subgrad}
   $J_{\text{lo}}$ and $J_{\text{hi}}$ in \eqref{eq:Jlo} are convex, and under Assumption~\ref{ass:cont}(a), cell by cell,
   $\nabla J_{\text{lo}}(q_{\text{lo}}) = G_{\text{lo}}(q_{\text{lo}}) - \alpha/2$ and
   $\nabla J_{\text{hi}}(q_{\text{hi}}) = \alpha/2 - G_{\text{hi}}(q_{\text{hi}})$.
\end{lemma}

\paragraph{Proof of Lemma~\ref{lem:subgrad}.}
For a scalar score $S$ with law $P$, the map $q\mapsto\rho_\tau(S-q)$ is convex for every realization, so $J(q)=\mathbb{E}[\rho_\tau(S-q)]$ is convex. For $h\neq 0$,
$\rho_\tau(S-q-h)-\rho_\tau(S-q) = -h\bigl(\tau - \mathbf{1}\{S<q\}\bigr) + O(|h|\,\mathbf{1}\{|S-q|\le|h|\})$.
Taking expectations, dividing by $h$, and using continuity of the law of $S$ at $q$ (Assumption~\ref{ass:cont}) to kill the remainder,
\[
   J'(q) = \Pr\{S<q\} - \tau.
\]
Applied cell-wise with $\tau=\alpha/2$ and $S=S^{\mathrm{lo}}$: $\nabla J_{\text{lo}} = G_{\text{lo}}(q_{\text{lo}})-\alpha/2$. With $\tau = 1-\alpha/2$ and $S=S^{\mathrm{hi}}$: $\Pr\{S^{\mathrm{hi}}<q\}-(1-\alpha/2) = \bigl(1-G_{\text{hi}}(q)\bigr)-1+\alpha/2 = \alpha/2 - G_{\text{hi}}(q)$. Averaging over cells preserves both statements. \qed

\paragraph{Proof of Proposition~\ref{prop:program}.}
The objective of \eqref{eq:program} is strictly decreasing in each $q_{\text{lo}}^{(t,v)}$ and strictly increasing in each $q_{\text{hi}}^{(t,v)}$, and the constraints decouple across cells and sides. Fix a cell. $G_{\text{lo}}$ is nondecreasing in $q_{\text{lo}}$, so the lower-side feasible set is $\{q_{\text{lo}} \le G_{\text{lo}}^{-1}(\alpha/2)\}$ and the width-minimal choice is the largest feasible value $q^{\star}_{\text{lo}} = G_{\text{lo}}^{-1}(\alpha/2)$, unique and attaining $G_{\text{lo}}(q^{\star}_{\text{lo}})=\alpha/2$ (activity) by strict monotonicity and continuity (Assumption~\ref{ass:cont}). The upper side is symmetric with $G_{\text{hi}}$ nonincreasing. For the exact-penalty claim: by Lemma~\ref{lem:subgrad}, $J_{\text{lo}}$ is convex with derivative $G_{\text{lo}}(q)-\alpha/2$, which is negative for $q<q^{\star}_{\text{lo}}$ and positive for $q>q^{\star}_{\text{lo}}$; hence $q^{\star}_{\text{lo}}$ is its unique minimizer (this is the Rockafellar--Uryasev quantile characterization~\citep{rockafellar2000optimization,koenker1978regression}). Finally, at any interior fixed point of \eqref{eq:dual-ascent} the projection is inactive, so $0 = \gamma(\bar F_{\text{lo}}-\alpha/2)$ forces $\bar F_{\text{lo}}=\alpha/2$, and likewise $\bar F_{\text{hi}}=\alpha/2$. \qed

\paragraph{Proof of Theorem~\ref{thm:consistency}.}
Write the population loss as a function of the deployed bounds $(l,u)$ with $u>l$ (so the crossing penalty vanishes on a neighbourhood and contributes no gradient). Using Lemma~\ref{lem:subgrad} for the pinball terms and dominated convergence for the miss terms,
\begin{align*}
   \frac{\partial}{\partial l}\,\mathbb{E}\bigl[(l-Y)_+\bigr] = \Pr\{Y<l\} = G_{\text{lo}}(l), \quad
   \frac{\partial}{\partial l}\,\tfrac{u-l}{1} = -1,
\end{align*}
so, collecting the width halves of \emph{both} side terms ($\lambda_{\text{lo}}/2 + \lambda_{\text{up}}/2$ multiplies $u-l$),
\begin{align*}
   \frac{\partial \mathcal{L}}{\partial l}
    & = \lambda_{\text{pin}}\bigl(G_{\text{lo}}(l)-\tfrac{\alpha}{2}\bigr)
   + \lambda_{\text{lo}}\tfrac{2}{\alpha}G_{\text{lo}}(l)
   - \tfrac{\lambda_{\text{lo}}+\lambda_{\text{up}}}{2},                    \\
   \frac{\partial \mathcal{L}}{\partial u}
    & = \lambda_{\text{pin}}\bigl(\tfrac{\alpha}{2}-G_{\text{hi}}(u)\bigr)
   - \lambda_{\text{up}}\tfrac{2}{\alpha}G_{\text{hi}}(u)
   + \tfrac{\lambda_{\text{lo}}+\lambda_{\text{up}}}{2}.
\end{align*}
Setting $\partial\mathcal{L}/\partial l = 0$ and solving for $G_{\text{lo}}(l)$ gives \eqref{eq:tilt}; the upper side is symmetric. For equal side weights $\lambda_{\text{lo}}=\lambda_{\text{up}}=\lambda$, the level reduces to
\[
   \frac{\lambda_{\text{pin}}\alpha/2 + \lambda}{\lambda_{\text{pin}} + 2\lambda/\alpha}
   = \frac{\alpha}{2}\cdot\frac{\lambda_{\text{pin}} + 2\lambda/\alpha}{\lambda_{\text{pin}} + 2\lambda/\alpha}
   = \frac{\alpha}{2},
\]
using $(2\lambda/\alpha)(\alpha/2) = \lambda$. For uniqueness of the miss weight, replace $2/\alpha$ by a generic $m$ in the calibration terms; the equal-weight stationarity condition becomes $\lambda_{\text{pin}}(F-\alpha/2) + \lambda(mF-1) = 0$ at $F=\alpha/2$, i.e.\ $\lambda(m\alpha/2 - 1)=0$, which for $\lambda>0$ forces $m = 2/\alpha$. \qed

\paragraph{Proof of Theorem~\ref{thm:equiv}.}
When the margins are the optimization variables, the bounds are $l = \hat Y^{\mathrm{lo}}+q_{\text{lo}}$ and $u = \hat Y^{\mathrm{hi}}+q_{\text{hi}}$, so $\partial/\partial q_{\text{lo}} = \partial/\partial l$ and $\partial/\partial q_{\text{hi}} = \partial/\partial u$ on the empirical loss, with the empirical violation fractions $\widehat F_{\text{lo}}, \widehat F_{\text{hi}}$ in place of $G_{\text{lo}}, G_{\text{hi}}$. From the displayed derivatives in the previous proof, with $\lambda_{\text{lo}}=\lambda_{\text{up}}=\lambda_{\text{cal}}$,
\begin{align*}
   \nabla_{q_{\text{lo}}}\mathcal{L}_n
    & = \lambda_{\text{pin}}\bigl(\widehat F_{\text{lo}}-\tfrac{\alpha}{2}\bigr)
   + \tfrac{2\lambda_{\text{cal}}}{\alpha}\widehat F_{\text{lo}} - \lambda_{\text{cal}}          \\
    & = \bigl(\lambda_{\text{pin}} + \tfrac{2\lambda_{\text{cal}}}{\alpha}\bigr)
   \bigl(\widehat F_{\text{lo}}-\tfrac{\alpha}{2}\bigr)
   = \kappa\bigl(\widehat F_{\text{lo}}-\tfrac{\alpha}{2}\bigr),
\end{align*}
again using $(2\lambda_{\text{cal}}/\alpha)(\alpha/2) = \lambda_{\text{cal}}$, and symmetrically $\nabla_{q_{\text{hi}}}\mathcal{L}_n = -\kappa(\widehat F_{\text{hi}}-\alpha/2)$. Mechanism B's projected gradient-descent step with step $\eta$ is therefore
\begin{align*}
   q_{\text{lo}} & \leftarrow \Pi_{\text{lo}}\bigl[q_{\text{lo}} - \eta\kappa(\widehat F_{\text{lo}}-\tfrac{\alpha}{2})\bigr], \\
   q_{\text{hi}} & \leftarrow \Pi_{\text{hi}}\bigl[q_{\text{hi}} + \eta\kappa(\widehat F_{\text{hi}}-\tfrac{\alpha}{2})\bigr],
\end{align*}
which is precisely Mechanism A's step \eqref{eq:dual-ascent} with $\gamma = \kappa\eta$. If both mechanisms filter the violation fractions through the same EMA \eqref{eq:ema}, the filtered signals coincide as well (the filter is a function of the shared iterates and stream), so by induction from a common initial state the two sequences of iterates are identical. Identical update maps also share fixed points for any positive steps, since $\kappa>0$ preserves the sign and zero set of the residual. A numerical replay of both recursions on a common stream confirms the identity to machine precision. \qed

\paragraph{Proof of Corollary~\ref{cor:aci}.}
With $H=V=1$, $\rho=0$, and batch size one, $\widehat F_{\text{lo},n} = \mathbf{1}\{Y_n < \text{lower}\}$ and $\widehat F_{\text{hi},n} = \mathbf{1}\{Y_n > \text{upper}\}$, and at most one of them is $1$. Averaging the two unprojected updates under the symmetric coupling $\sigma = q_{\text{hi}} = -q_{\text{lo}}$,
\[
   \sigma_{n+1} = \sigma_n + \tfrac{\gamma}{2}\bigl(\widehat F_{\text{lo},n} + \widehat F_{\text{hi},n} - \alpha\bigr)
   = \sigma_n + \tfrac{\gamma}{2}(\mathrm{err}_n - \alpha),
\]
since $\widehat F_{\text{lo},n}+\widehat F_{\text{hi},n} = \mathbf{1}\{Y_n\notin \hat C_n\} = \mathrm{err}_n$. This is the \textsc{Aci} radius recursion with step $\gamma/2$. \qed

\paragraph{Proof of Theorem~\ref{thm:tracking}.}
\emph{Telescoping.} Summing the unprojected recursion over $n=1,\dots,T$ gives $\delta_{T+1}-\delta_1 = \gamma\sum_{n=1}^T(\bar F_n - \alpha/2)$, hence
\[
   \Bigl|\tfrac{1}{T}\textstyle\sum_n \bar F_n - \tfrac{\alpha}{2}\Bigr| = \frac{|\delta_{T+1}-\delta_1|}{\gamma T}.
\]
\emph{EMA bookkeeping.} With $\bar F_1 = \widehat F_1$ and $\bar F_n = \rho\bar F_{n-1} + (1-\rho)\widehat F_n$, expanding gives $\sum_{n=1}^T \bar F_n = \sum_{k=1}^T w_{k}\widehat F_k$ with $w_k = 1-\rho^{\,T-k+1}$ for $k\ge 2$ and $w_1 = (1-\rho^{T})/(1-\rho)$. Therefore
\begin{align*}
   \Bigl|\sum_{n=1}^T \bar F_n - \sum_{n=1}^T \widehat F_n\Bigr|
    & \le \max\Bigl\{\sum_{k\ge 2}\rho^{\,T-k+1},\; \tfrac{1-\rho^{T}}{1-\rho}-1\Bigr\} \\
    & \le \frac{\rho}{1-\rho},
\end{align*}
using $\widehat F_k\in[0,1]$ and noting the two error terms have opposite signs. Dividing by $T$ and combining with the telescoping identity yields the stated bound.
\emph{Self-boundedness.} Suppose $\delta_n$ first exceeds $M$ at time $n_0$; the overshoot at $n_0$ is at most $\gamma$ (one step of size at most $\gamma$). For $n\ge n_0$ with $\delta_n> M$, every score is covered, so $\widehat F_n = 0$ and $\bar F_n \le \rho^{\,n-n_0+1}$; the total further increase is at most $\gamma\sum_{j\ge 1}\rho^{j} = \gamma\rho/(1-\rho)$ before the update turns negative ($\bar F_n<\alpha/2$) and $\delta$ decreases. Hence $\sup_n \delta_n \le M + \gamma(1+\rho/(1-\rho))$; the lower bound is symmetric. Substituting into the tracking bound gives the $O(1/(\gamma T))$ rate.
This proves part~(a); the telescoping step is the argument of \citet[Prop.~4.1]{gibbs2021adaptive}, and the EMA bookkeeping is the new ingredient.
\emph{Part (b): projection.} The projection $\Pi_{\text{hi}}[\,\cdot\,] = \max\{\cdot\,,\kappa_{\min}\}$ can only \emph{raise} the upper margin relative to the unprojected step, so $\delta_{n+1} \ge \delta_n + \gamma(\bar F_n - \alpha/2)$ for every $n$. Summing gives $\gamma\sum_{n}(\bar F_n - \alpha/2) \le \delta_{T+1}-\delta_1$, and with the EMA bookkeeping above, $\tfrac{1}{T}\sum_n \widehat F_n \le \alpha/2 + |\delta_{T+1}-\delta_1|/(\gamma T) + \rho/((1-\rho)T)$: the guarantee against under-coverage survives projection. The matching lower estimate needs equality in every step, i.e.\ it holds on any stretch where the projection is inactive. It can fail otherwise: at $q_{\text{hi}}=\kappa_{\min}$ with $\bar F_{\text{hi}}<\alpha/2$ the projection holds the margin in place, and the side stays over-covered. \qed

\begin{proposition}[Warm-start coverage]\label{prop:warmstart}
   Fix a cell $(t,v)$ and let $s^{(t,v)}_1,\dots,s^{(t,v)}_{n_{\mathrm{cal}}}$ be the calibration scores of that cell, exchangeable with the test score $s^{(t,v)}_{n_{\mathrm{cal}}+1}$. If the warm start uses the conformal quantile $\hat q = s^{(t,v)}_{(\lceil (1-\alpha)(n_{\mathrm{cal}}+1)\rceil)}$ (order statistic), then
   $\Pr\{Y \in [\hat Y^{\mathrm{lo}}-\hat q,\; \hat Y^{\mathrm{hi}}+\hat q]\} \ge 1-\alpha$ for that cell.
\end{proposition}
\paragraph{Proof.}
The coverage event is $\{s^{(t,v)}_{n_{\mathrm{cal}}+1} \le \hat q\}$, since $\max(\hat Y^{\mathrm{lo}}-Y,\,Y-\hat Y^{\mathrm{hi}})\le \hat q$ iff $Y$ lies in the stated interval. The claim is the standard split-conformal quantile lemma~\citep{vovk2005algorithmic,lei2018distribution} applied to the scores of the cell. \qed

\begin{remark}
   The implementation computes the empirical $(1-\alpha)$-quantile with linear interpolation rather than the $\lceil(1-\alpha)(n_{\mathrm{cal}}+1)\rceil$-th order statistic, so the warm start carries the guarantee only up to a $1-\alpha-O(1/n_{\mathrm{cal}})$ term. Because validation windows do not overlap, each cell has only $n_{\mathrm{cal}}\approx 36$ scores, so this term is not negligible: uncorrected split conformal under-covers at every horizon (EC $0.85/0.87/0.84/0.83$ for horizons 1--8/9--24/25--48/49--96), and with the correction it reaches EC $0.904$ at a wider MPIW of $1.725$ (Appendix~B.9). LaCQF keeps the uncorrected warm start and lets the online update of Theorem~\ref{thm:tracking} remove the residual under-coverage.
\end{remark}

\section{Additional Experiments}
\label{app:experiments}

Unless stated otherwise, the experiments in this section use seed $2026$, horizon $H=96$, and the per-dataset settings of Table~\ref{tab:app-hyper}. The backbone-controlled study (B.9) uses seeds $\{2026, 2027, 2028\}$ on all eight datasets.

\begin{figure}[t!]
   \centering
   \includegraphics[width=\columnwidth]{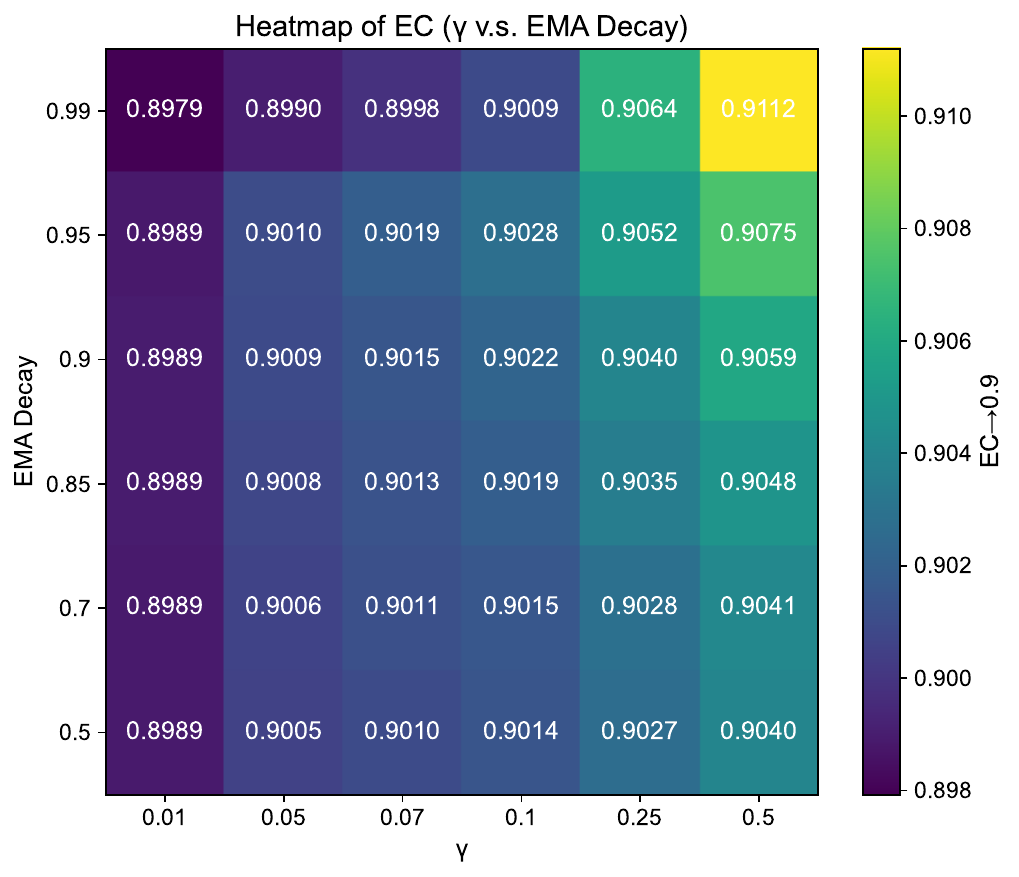}
   \caption{$\gamma\times\rho$ sensitivity heatmap (mean empirical coverage over the eight benchmarks, seed $2026$). Across all $36$ settings mean \textsc{EC} stays within $[0.898, 0.911]$; larger $\gamma$ and $\rho$ push toward mild over-coverage, confirming robustness over nearly two orders of magnitude in both hyperparameters (numeric values in Table~\ref{tab:app-grid}). The same monotonic pattern holds on every individual dataset.}
   \label{fig:heatmap}
\end{figure}

\paragraph{B.1. Ablation heatmap.}
Figure~\ref{fig:heatmap} shows the $\gamma\times\rho$ sensitivity heatmap (mean empirical coverage over the eight benchmarks, seed $2026$); Table~\ref{tab:app-grid} reports the underlying numeric grid for \textsc{EC} and \textsc{CE}. Consistently with the bias--variance reading of Theorem~\ref{thm:tracking}, coverage error is smallest at large $\gamma$ with moderate $\rho$ and grows at $\rho=0.99$, where the long EMA memory lags the stream.

\begin{table}[t!]
   \centering
   \caption{Numeric $\gamma\times\rho$ ablation grid: mean \textsc{EC} (top) and \textsc{CE} (bottom) over the eight benchmarks (seed $2026$). Columns are EMA decays $\rho$.}
   \label{tab:app-grid}
   \scriptsize
   \setlength{\tabcolsep}{4pt}
   \begin{tabularx}{\columnwidth}{l*{6}{Y}}
      \toprule
      $\gamma\,\backslash\,\rho$ & 0.50   & 0.70   & 0.85   & 0.90   & 0.95   & 0.99   \\
      \midrule
      \multicolumn{7}{l}{\emph{Empirical coverage} (\textsc{EC}$\rightarrow$0.9)}      \\
      0.01                       & 0.8989 & 0.8989 & 0.8989 & 0.8989 & 0.8989 & 0.8979 \\
      0.05                       & 0.9005 & 0.9006 & 0.9008 & 0.9009 & 0.9010 & 0.8990 \\
      0.07                       & 0.9010 & 0.9011 & 0.9013 & 0.9015 & 0.9019 & 0.8998 \\
      0.10                       & 0.9014 & 0.9015 & 0.9019 & 0.9022 & 0.9028 & 0.9009 \\
      0.25                       & 0.9027 & 0.9028 & 0.9035 & 0.9040 & 0.9052 & 0.9064 \\
      0.50                       & 0.9040 & 0.9041 & 0.9048 & 0.9059 & 0.9075 & 0.9112 \\
      \midrule
      \multicolumn{7}{l}{\emph{Calibration error} (\textsc{CE}$\downarrow$)}           \\
      0.01                       & 0.0087 & 0.0087 & 0.0088 & 0.0088 & 0.0089 & 0.0095 \\
      0.05                       & 0.0060 & 0.0060 & 0.0060 & 0.0060 & 0.0063 & 0.0083 \\
      0.07                       & 0.0052 & 0.0051 & 0.0052 & 0.0053 & 0.0060 & 0.0085 \\
      0.10                       & 0.0044 & 0.0043 & 0.0044 & 0.0049 & 0.0058 & 0.0088 \\
      0.25                       & 0.0024 & 0.0028 & 0.0036 & 0.0043 & 0.0057 & 0.0103 \\
      0.50                       & 0.0018 & 0.0024 & 0.0036 & 0.0045 & 0.0060 & 0.0128 \\
      \bottomrule
   \end{tabularx}
\end{table}

\paragraph{B.2. Decomposition mode comparison.}
\textsc{ma} vs.\ \textsc{ema} vs.\ \textsc{fourier} on all eight datasets (seed $2026$). Table~\ref{tab:app-b3} reports the full per-dataset grid. All three decompositions keep empirical coverage within $0.887$--$0.908$ and sharpness within a few percent of each other; \textsc{ma} (the default) is never worse than the alternatives by more than $0.02$ in EC and $0.13$ in MPIW. Decomposition is therefore \emph{not} a necessary condition for LaCQF's robustness; it is a cheap, optional refinement.

\begin{table}[t!]
   \centering
   \caption{Decomposition-mode ablation (EC / CE / MPIW / WS) on all eight benchmarks.}
   \label{tab:app-b3}
   \small
   \setlength{\tabcolsep}{3.5pt}
   \begin{tabularx}{\columnwidth}{@{}ll*{4}{Y}@{}}
      \toprule
      Dataset     & Decomp           & \textsc{EC}$\rightarrow$0.9 & \textsc{CE}$\downarrow$ & \textsc{MPIW}$\downarrow$ & \textsc{WS}$\downarrow$ \\
      \midrule
      ETTh1       & \textsc{ma}      & 0.907                       & 0.0048                  & 2.148                     & 2.705                   \\
      ETTh1       & \textsc{ema}     & 0.906                       & 0.0043                  & 2.241                     & 2.805                   \\
      ETTh1       & \textsc{fourier} & 0.907                       & 0.0048                  & 2.148                     & 2.698                   \\
      ETTh2       & \textsc{ma}      & 0.889                       & 0.0133                  & 1.252                     & 1.774                   \\
      ETTh2       & \textsc{ema}     & 0.889                       & 0.0130                  & 1.280                     & 1.782                   \\
      ETTh2       & \textsc{fourier} & 0.887                       & 0.0136                  & 1.252                     & 1.779                   \\
      ETTm1       & \textsc{ma}      & 0.908                       & 0.0059                  & 1.994                     & 2.562                   \\
      ETTm1       & \textsc{ema}     & 0.908                       & 0.0051                  & 2.047                     & 2.616                   \\
      ETTm1       & \textsc{fourier} & 0.908                       & 0.0057                  & 2.002                     & 2.567                   \\
      ETTm2       & \textsc{ma}      & 0.900                       & 0.0009                  & 0.976                     & 1.333                   \\
      ETTm2       & \textsc{ema}     & 0.901                       & 0.0012                  & 0.999                     & 1.349                   \\
      ETTm2       & \textsc{fourier} & 0.899                       & 0.0012                  & 0.982                     & 1.340                   \\
      JenaClimate & \textsc{ma}      & 0.903                       & 0.0017                  & 2.117                     & 2.820                   \\
      JenaClimate & \textsc{ema}     & 0.902                       & 0.0011                  & 2.157                     & 2.858                   \\
      JenaClimate & \textsc{fourier} & 0.901                       & 0.0007                  & 2.123                     & 2.831                   \\
      Electricity & \textsc{ma}      & 0.901                       & 0.0059                  & 1.129                     & 1.631                   \\
      Electricity & \textsc{ema}     & 0.899                       & 0.0012                  & 1.234                     & 1.740                   \\
      Electricity & \textsc{fourier} & 0.900                       & 0.0062                  & 1.122                     & 1.630                   \\
      Traffic     & \textsc{ma}      & 0.894                       & 0.0024                  & 1.350                     & 2.195                   \\
      Traffic     & \textsc{ema}     & 0.895                       & 0.0023                  & 1.477                     & 2.311                   \\
      Traffic     & \textsc{fourier} & 0.894                       & 0.0028                  & 1.342                     & 2.191                   \\
      Solar       & \textsc{ma}      & 0.893                       & 0.0183                  & 1.071                     & 2.067                   \\
      Solar       & \textsc{ema}     & 0.890                       & 0.0193                  & 1.117                     & 2.112                   \\
      Solar       & \textsc{fourier} & 0.891                       & 0.0183                  & 1.102                     & 2.094                   \\
      \bottomrule
   \end{tabularx}
\end{table}

\begin{figure}[t!]
   \centering
   \includegraphics[width=\columnwidth]{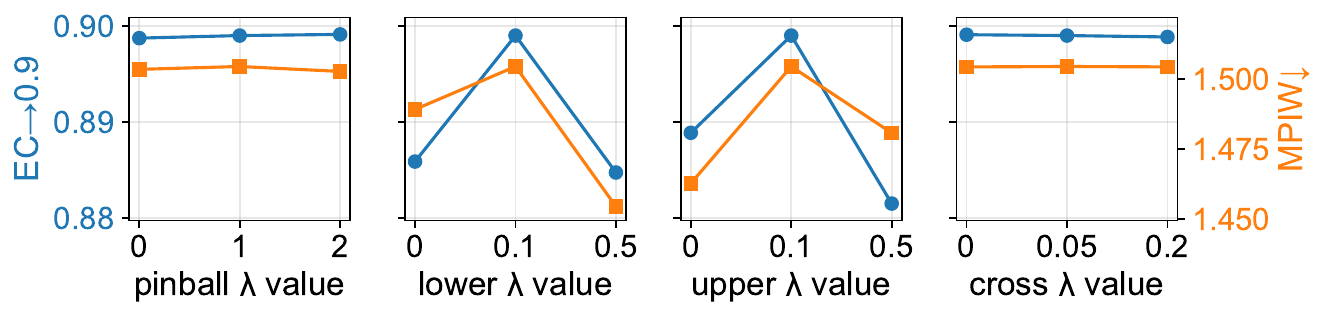}
   \caption{Lagrangian loss-weight sweep (eight-dataset mean). Empirical coverage (EC), calibration error (CE), mean interval width (MPIW), and Winkler score (WS) across the swept weights $(\lambda_{\text{pin}}, \lambda_{\text{lo}}, \lambda_{\text{up}}, \lambda_{\text{cross}})$; all metrics stay nearly flat over moderate weight changes, supporting the default $(1.0, 0.1, 0.1, 0.05)$.}
   \label{fig:loss}
\end{figure}

\paragraph{B.3. Lagrangian loss weights.}
Sensitivity to $(\lambda_{\text{pin}}, \lambda_{\text{lo}}, \lambda_{\text{up}}, \lambda_{\text{cross}})$ around the default $(1.0, 0.1, 0.1, 0.05)$ (seed $2026$; Figure~\ref{fig:loss} shows the eight-dataset mean and Table~\ref{tab:loss} the numeric values). The table reads directly against Theorem~\ref{thm:consistency}: every \emph{equal-side-weight} perturbation ($\lambda_{\text{pin}}\in\{0,2\}$, $\lambda_{\text{cross}}\in\{0,0.2\}$) leaves \textsc{EC} at $0.899$ with \textsc{CE} $0.007$ (the weight-invariance the theorem predicts), while every \emph{unequal-side} perturbation ($\lambda_{\text{lo}}\neq\lambda_{\text{up}}$) tilts coverage to $0.881$--$0.889$, the direction and magnitude of the tilted-level formula \eqref{eq:tilt}.

 Removing the pinball term ($\lambda_{\text{pin}}\!=\!0$) leaves both coverage (EC $0.899$) and quantile loss essentially unchanged, consistent with Theorem~\ref{thm:consistency}, under which the calibration terms alone already target the same nominal quantiles when the side weights are equal; we keep the pinball term as the primary fitting signal. Zeroing a one-sided penalty ($\lambda_{\text{lo}}\!=\!0$ or $\lambda_{\text{up}}\!=\!0$) drops EC to $\approx 0.88$, in line with the tilted-level formula \eqref{eq:tilt}, which predicts the zeroed side's violation rate doubles to $0.10$ (predicted EC $\approx 0.87$); zeroing the crossing penalty ($\lambda_{\text{cross}}\!=\!0$) leaves EC essentially unchanged (within $0.0003$) but admits occasional quantile crossings. Within the moderate ranges tested the method is insensitive to the exact weights, exactly as the weight-invariance of Theorem~\ref{thm:consistency} implies.

\paragraph{B.4. Fixed-point robustness validation.}
Variant A (frozen margins, full split-conformal warm start) vs.\ variant B (learnable margins, whose pipeline blends the warm start with the margins' prior state, hence a systematically different initial margin tensor) on the eight benchmarks (seed $2026$; Table~\ref{tab:mech}); both share the same online dual-ascent rule, so the comparison isolates initialization. Coverage and sharpness agree to within $1.2$ points in EC and $6\%$ in MPIW on every dataset (WS and QL agree even more closely), supporting the fixed-point characterisation of Proposition~\ref{prop:program} and the shared-fixed-point consequence of Theorem~\ref{thm:equiv}. The per-cell $|\Delta q|$ columns quantify the margin-space gap: it is small on low-dimensional datasets (e.g.\ ETTh1 $0.34$) but reaches $5.36$ on Traffic, where the pooled constraint leaves the per-cell margin profile unconstrained and the per-side shift preserves each run's initial profile. The equivalence is thus exact in \emph{outcome} (coverage/sharpness) space and approximate in $q$ itself, a distinction the main text makes explicit.

\paragraph{B.5. Per-cell margin statistics.}

Mean, std, and asymmetry of the learned $(q_{\text{lo}}, q_{\text{hi}})$ tensors across datasets (seed $2026$). By construction $q_{\text{lo}}<0$ (raises the lower bound, shrinking the interval) and $q_{\text{hi}}>0$ (widens the upper bound). JenaClimate has the largest mean $|q|\approx 0.076$, consistent with its strong seasonality, while Solar has the smallest ($0.009$). The dataset-averaged \emph{asymmetry ratio} $|q_{\text{hi}}|/|q_{\text{lo}}|$ is $1.00$ for every dataset: the asymmetry is a \emph{per-cell} phenomenon (Figure~\ref{fig:q} in the main text shows the per-horizon profile), not an aggregate one. Traffic shows the largest per-cell spread ($q_{\text{lo}}$ std $0.122$, min $-5.36$), which reflects how hard $862$ variables are to calibrate.

\begin{table*}[t!]
   \centering
   \caption{Full metric grid: all eight metrics (mean $\pm$ std over the eight benchmarks, seed $2026$) for every backbone$\times$calibration combination and LaCQF. Arrows denote the preferred direction; \textsc{EC} targets $0.9$.}
   \label{tab:app-fullgrid}
   \scriptsize
   \setlength{\tabcolsep}{3.5pt}
   \begin{tabularx}{\textwidth}{l*{8}{Y}}
      \toprule
      Model (Calib.) & \textsc{QL}$\downarrow$ & \textsc{EC}$\rightarrow$0.9 & \textsc{CE}$\downarrow$ & \textsc{MPIW}$\downarrow$ & \textsc{WS}$\downarrow$ & \textsc{CCV}$\downarrow$ & \textsc{CD}$\downarrow$ & \textsc{MACF}$\downarrow$ \\
      \midrule
      AR & 0.111$\pm$0.001 & 0.882$\pm$0.001 & 0.026$\pm$0.001 & 1.446$\pm$0.101 & 2.217$\pm$0.353 & 0.074$\pm$0.000 & 0.092$\pm$0.001 & 0.261$\pm$0.001 \\
      AR (SC) & 0.114$\pm$0.001 & 0.830$\pm$0.002 & 0.035$\pm$0.001 & 1.369$\pm$0.102 & 2.272$\pm$0.286 & 0.081$\pm$0.000 & 0.142$\pm$0.003 & 0.287$\pm$0.001 \\
      AR (ACI) & 0.117$\pm$0.001 & 0.820$\pm$0.002 & 0.039$\pm$0.001 & 1.358$\pm$0.105 & 2.340$\pm$0.269 & 0.082$\pm$0.000 & 0.149$\pm$0.003 & 0.292$\pm$0.001 \\
      GAR & 0.329$\pm$0.009 & 0.020$\pm$0.000 & 0.469$\pm$0.003 & -0.033$\pm$0.002 & 6.572$\pm$3.478 & 0.807$\pm$0.246 & 0.021$\pm$0.000 & 0.051$\pm$0.003 \\
      GAR (SC) & 0.128$\pm$0.001 & 0.841$\pm$0.002 & 0.040$\pm$0.000 & 1.294$\pm$0.096 & 2.561$\pm$0.493 & 0.099$\pm$0.001 & 0.092$\pm$0.003 & 0.402$\pm$0.006 \\
      GAR (ACI) & 0.126$\pm$0.001 & 0.848$\pm$0.002 & 0.037$\pm$0.000 & 1.308$\pm$0.101 & 2.512$\pm$0.471 & 0.098$\pm$0.001 & 0.089$\pm$0.003 & 0.391$\pm$0.005 \\
      LSTM & 0.278$\pm$0.025 & 0.573$\pm$0.021 & 0.151$\pm$0.020 & 0.844$\pm$0.074 & 5.562$\pm$10.155 & 0.206$\pm$0.007 & 0.121$\pm$0.004 & 0.512$\pm$0.010 \\
      LSTM (SC) & 0.183$\pm$0.003 & 0.843$\pm$0.003 & 0.055$\pm$0.001 & 2.118$\pm$1.111 & 3.659$\pm$1.281 & 0.112$\pm$0.003 & 0.070$\pm$0.003 & 0.372$\pm$0.024 \\
      LSTM (ACI) & 0.180$\pm$0.003 & 0.846$\pm$0.003 & 0.055$\pm$0.001 & 2.121$\pm$1.114 & 3.597$\pm$1.193 & 0.111$\pm$0.002 & 0.070$\pm$0.003 & 0.370$\pm$0.025 \\
      DLinear & 0.115$\pm$0.001 & 0.886$\pm$0.001 & 0.023$\pm$0.000 & 1.424$\pm$0.134 & 2.296$\pm$0.467 & 0.078$\pm$0.001 & 0.062$\pm$0.001 & 0.316$\pm$0.007 \\
      DLinear (SC) & 0.115$\pm$0.001 & 0.828$\pm$0.002 & 0.037$\pm$0.001 & 1.307$\pm$0.139 & 2.291$\pm$0.376 & 0.093$\pm$0.001 & 0.100$\pm$0.003 & 0.424$\pm$0.016 \\
      DLinear (ACI) & 0.118$\pm$0.001 & 0.817$\pm$0.003 & 0.042$\pm$0.001 & 1.297$\pm$0.141 & 2.352$\pm$0.381 & 0.093$\pm$0.001 & 0.105$\pm$0.003 & 0.432$\pm$0.019 \\
      iTransformer & 0.122$\pm$0.003 & 0.822$\pm$0.006 & 0.055$\pm$0.004 & 1.190$\pm$0.106 & 2.446$\pm$1.240 & 0.112$\pm$0.003 & 0.091$\pm$0.002 & 0.393$\pm$0.007 \\
      iTransformer (SC) & 0.114$\pm$0.002 & 0.840$\pm$0.001 & 0.049$\pm$0.001 & 1.363$\pm$0.246 & 2.289$\pm$0.867 & 0.097$\pm$0.001 & 0.099$\pm$0.003 & 0.371$\pm$0.006 \\
      iTransformer (ACI) & 0.115$\pm$0.002 & 0.842$\pm$0.002 & 0.045$\pm$0.001 & 1.365$\pm$0.251 & 2.292$\pm$0.834 & 0.095$\pm$0.001 & 0.097$\pm$0.002 & 0.374$\pm$0.009 \\
      PatchTST & 0.100$\pm$0.001 & 0.865$\pm$0.001 & 0.016$\pm$0.000 & 1.371$\pm$0.196 & 2.002$\pm$0.322 & 0.092$\pm$0.001 & 0.086$\pm$0.001 & 0.349$\pm$0.006 \\
      PatchTST (SC) & 0.105$\pm$0.001 & 0.867$\pm$0.004 & 0.019$\pm$0.000 & 1.426$\pm$0.220 & 2.094$\pm$0.346 & 0.077$\pm$0.000 & 0.099$\pm$0.005 & 0.315$\pm$0.001 \\
      PatchTST (ACI) & 0.106$\pm$0.001 & 0.863$\pm$0.005 & 0.021$\pm$0.000 & 1.420$\pm$0.221 & 2.111$\pm$0.354 & 0.077$\pm$0.000 & 0.101$\pm$0.005 & 0.316$\pm$0.001 \\
      \midrule
      \textbf{LaCQF (Ours)} & 0.107$\pm$0.001 & \textbf{0.899}$\pm$0.000 & \textbf{0.007}$\pm$0.000 & 1.504$\pm$0.246 & 2.136$\pm$0.286 & 0.080$\pm$0.001 & 0.076$\pm$0.001 & 0.262$\pm$0.001 \\
      \bottomrule
   \end{tabularx}
\end{table*}

\begin{table*}[t!]
   \centering
   \caption{Per-dataset empirical coverage (\textsc{EC}$\rightarrow$0.9) and Winkler score (\textsc{WS}$\downarrow$) for every backbone$\times$calibration combination and LaCQF (seed $2026$).}
   \label{tab:app-perds}
   \scriptsize
   \setlength{\tabcolsep}{2.5pt}
   \begin{tabularx}{\textwidth}{l*{16}{Y}}
      \toprule
      & \multicolumn{2}{c}{ETTh1} & \multicolumn{2}{c}{ETTh2} & \multicolumn{2}{c}{ETTm1} & \multicolumn{2}{c}{ETTm2} & \multicolumn{2}{c}{JenaClim.} & \multicolumn{2}{c}{Electr.} & \multicolumn{2}{c}{Traffic} & \multicolumn{2}{c}{Solar} \\
      \cmidrule(lr){2-3}\cmidrule(lr){4-5}\cmidrule(lr){6-7}\cmidrule(lr){8-9}\cmidrule(lr){10-11}\cmidrule(lr){12-13}\cmidrule(lr){14-15}\cmidrule(lr){16-17}
      Model (Calib.) & EC & WS & EC & WS & EC & WS & EC & WS & EC & WS & EC & WS & EC & WS & EC & WS \\
      \midrule
      AR & 0.858 & 2.84 & 0.910 & 2.02 & 0.887 & 2.51 & 0.914 & 1.54 & 0.835 & 3.17 & 0.892 & 1.61 & 0.852 & 2.30 & 0.908 & 1.74 \\
      AR (SC) & 0.790 & 2.98 & 0.889 & 2.00 & 0.850 & 2.53 & 0.869 & 1.57 & 0.836 & 2.90 & 0.816 & 1.84 & 0.759 & 2.55 & 0.828 & 1.80 \\
      AR (ACI) & 0.784 & 3.03 & 0.888 & 2.01 & 0.840 & 2.66 & 0.856 & 1.72 & 0.830 & 2.89 & 0.804 & 1.93 & 0.749 & 2.63 & 0.813 & 1.85 \\
      GAR & 0.015 & 8.87 & 0.033 & 7.03 & 0.012 & 7.67 & 0.032 & 5.27 & 0.042 & 9.17 & 0.001 & 4.68 & 0.023 & 5.26 & 0.002 & 4.61 \\
      GAR (SC) & 0.811 & 3.28 & 0.899 & 1.83 & 0.855 & 2.71 & 0.896 & 1.39 & 0.833 & 3.12 & 0.790 & 2.08 & 0.771 & 3.13 & 0.868 & 2.93 \\
      GAR (ACI) & 0.817 & 3.20 & 0.903 & 1.82 & 0.866 & 2.57 & 0.901 & 1.38 & 0.844 & 3.09 & 0.802 & 2.03 & 0.777 & 3.10 & 0.871 & 2.90 \\
      LSTM & 0.473 & 8.38 & 0.635 & 6.25 & 0.425 & 7.13 & 0.578 & 4.74 & 0.350 & 11.65 & 0.635 & 3.10 & 0.598 & 3.87 & 0.793 & 2.19 \\
      LSTM (SC) & 0.806 & 4.84 & 0.947 & 3.97 & 0.855 & 4.12 & 0.880 & 3.88 & 0.809 & 5.61 & 0.787 & 2.61 & 0.794 & 3.30 & 0.829 & 2.14 \\
      LSTM (ACI) & 0.808 & 4.79 & 0.947 & 3.95 & 0.861 & 3.97 & 0.892 & 3.74 & 0.817 & 5.51 & 0.788 & 2.60 & 0.795 & 3.28 & 0.820 & 2.14 \\
      DLinear & 0.870 & 3.07 & 0.928 & 1.91 & 0.847 & 2.96 & 0.904 & 1.54 & 0.867 & 3.19 & 0.898 & 1.74 & 0.881 & 2.30 & 0.892 & 1.66 \\
      DLinear (SC) & 0.818 & 3.12 & 0.902 & 1.83 & 0.853 & 2.70 & 0.867 & 1.45 & 0.846 & 2.90 & 0.760 & 2.08 & 0.761 & 2.56 & 0.817 & 1.68 \\
      DLinear (ACI) & 0.813 & 3.16 & 0.900 & 1.84 & 0.850 & 2.71 & 0.857 & 1.48 & 0.841 & 2.95 & 0.741 & 2.31 & 0.748 & 2.66 & 0.785 & 1.71 \\
      iTransformer & 0.811 & 3.04 & 0.730 & 3.23 & 0.742 & 3.08 & 0.866 & 1.59 & 0.732 & 4.24 & 0.885 & 1.48 & 0.878 & 1.93 & 0.936 & 0.98 \\
      iTransformer (SC) & 0.833 & 3.02 & 0.885 & 2.70 & 0.824 & 2.66 & 0.879 & 1.57 & 0.776 & 3.80 & 0.840 & 1.57 & 0.807 & 2.06 & 0.873 & 0.93 \\
      iTransformer (ACI) & 0.833 & 3.03 & 0.887 & 2.69 & 0.829 & 2.62 & 0.877 & 1.57 & 0.776 & 3.79 & 0.871 & 1.55 & 0.800 & 2.08 & 0.860 & 1.00 \\
      PatchTST & 0.854 & 2.68 & 0.865 & 1.85 & 0.898 & 2.39 & 0.864 & 1.33 & 0.894 & 2.66 & 0.871 & 1.84 & 0.850 & 2.10 & 0.825 & 1.17 \\
      PatchTST (SC) & 0.849 & 2.78 & 0.886 & 1.94 & 0.907 & 2.39 & 0.894 & 1.32 & 0.919 & 2.70 & 0.756 & 2.20 & 0.791 & 2.25 & 0.934 & 1.17 \\
      PatchTST (ACI) & 0.847 & 2.78 & 0.886 & 1.94 & 0.905 & 2.39 & 0.893 & 1.32 & 0.916 & 2.70 & 0.738 & 2.31 & 0.784 & 2.28 & 0.934 & 1.17 \\
      \midrule
      \textbf{LaCQF (Ours)} & 0.907 & 2.70 & 0.887 & 1.78 & 0.908 & 2.56 & 0.900 & 1.33 & 0.902 & 2.82 & 0.900 & 1.63 & 0.894 & 2.19 & 0.893 & 2.07 \\
      \bottomrule
   \end{tabularx}
\end{table*}

\paragraph{B.6. Window-level coverage of LaCQF.}
\begin{figure*}[t!]
   \centering
   \includegraphics[width=0.85\textwidth]{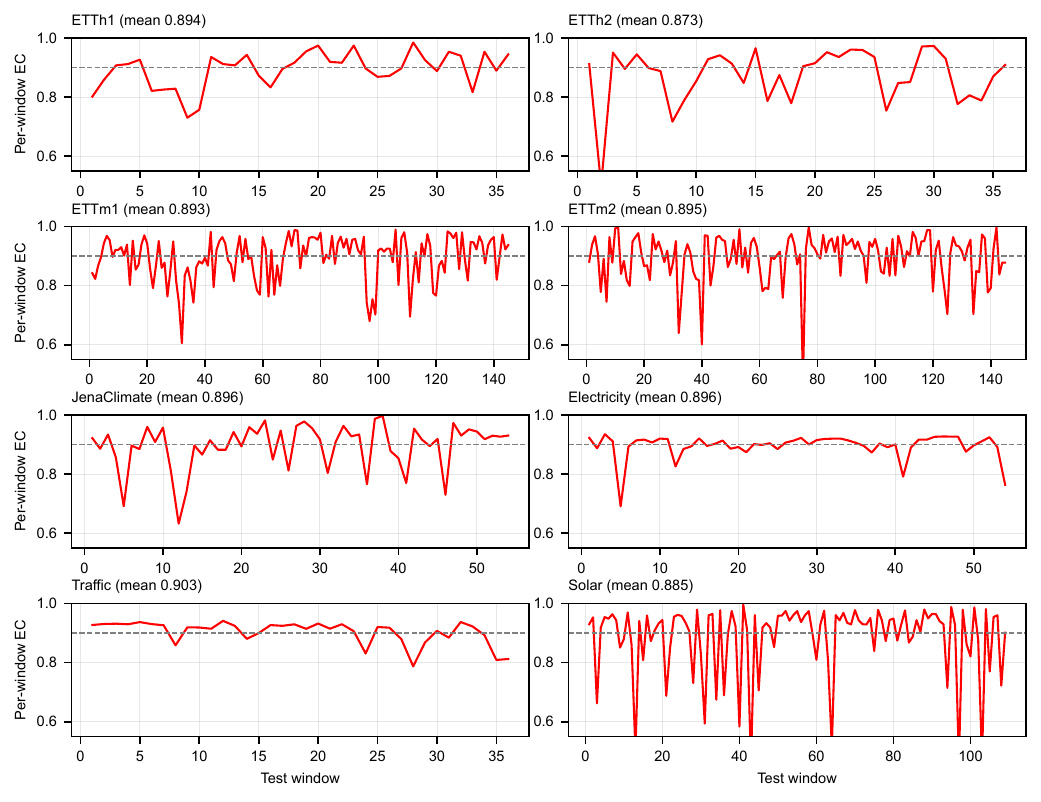}
   \caption{Per-window empirical coverage of LaCQF over the test split of each benchmark (seed $2026$); the dashed line is the $0.90$ target and the panel title gives the mean over windows.}
   \label{fig:drift}
\end{figure*}
Figure~\ref{fig:drift} shows LaCQF's empirical coverage on sliding test windows. Pooled over the $615$ windows of the eight benchmarks, the per-window coverage averages $0.892$; the within-dataset standard deviation ranges from $0.039$ (Traffic) and $0.041$ (Electricity) to $0.124$ (Solar), with mean $0.074$. Solar has the largest variation because of its diurnal zero-generation periods. The online evolution of the margins behind these windows is shown in B.7. (A per-window comparison with the baseline arms was also run, but it reloaded checkpoints through a separate evaluation pipeline whose no-calibration and split-conformal numbers do not match the main baseline run of Table~\ref{tab:main}; we therefore do not report it.)

\begin{figure}[t!]
   \centering
   \includegraphics[width=\columnwidth]{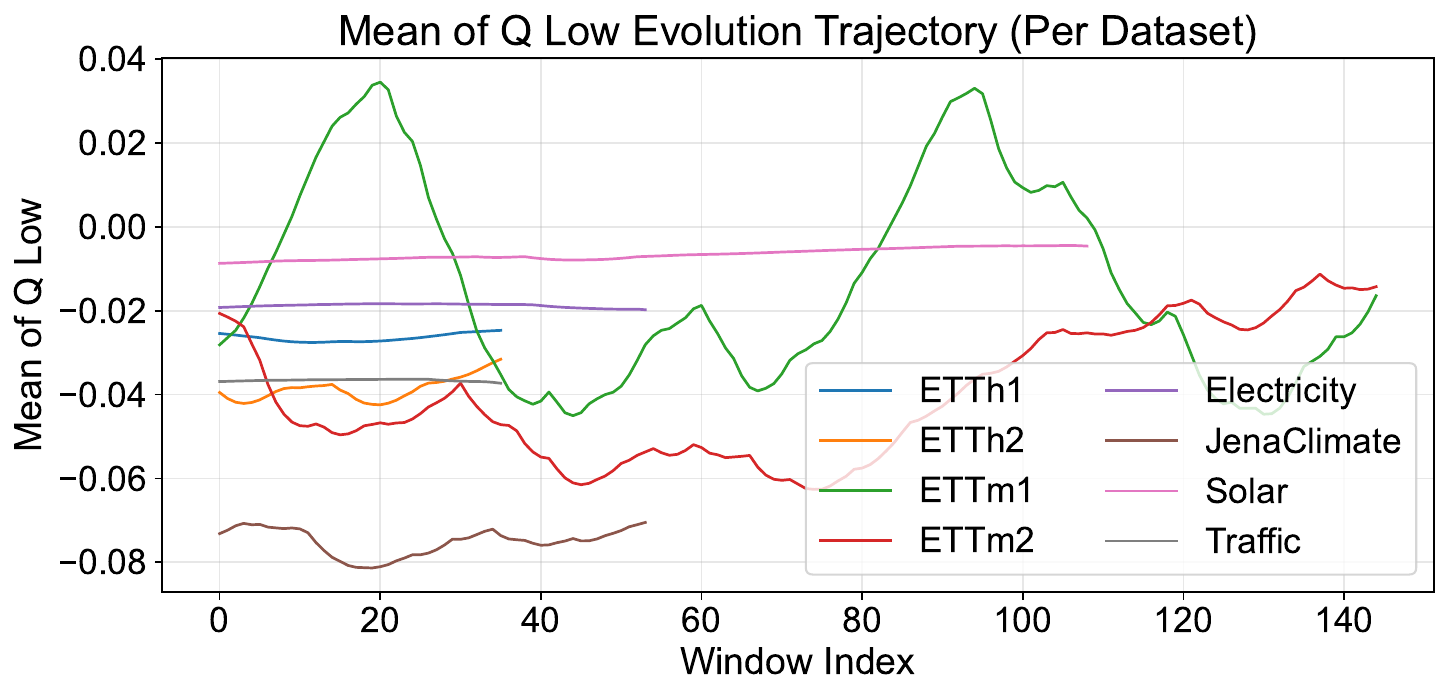}
   \caption{Online evolution of the lower-side margin $q_{\text{lo}}$ across the test windows (seed $2026$, all eight benchmarks). $q_{\text{lo}}<0$ on every window; it lifts toward $0$ (interval shrink) whenever its side becomes over-covered.}
   \label{fig:q-traj-lo}
\end{figure}

\begin{figure}[t!]
   \centering
   \includegraphics[width=\columnwidth]{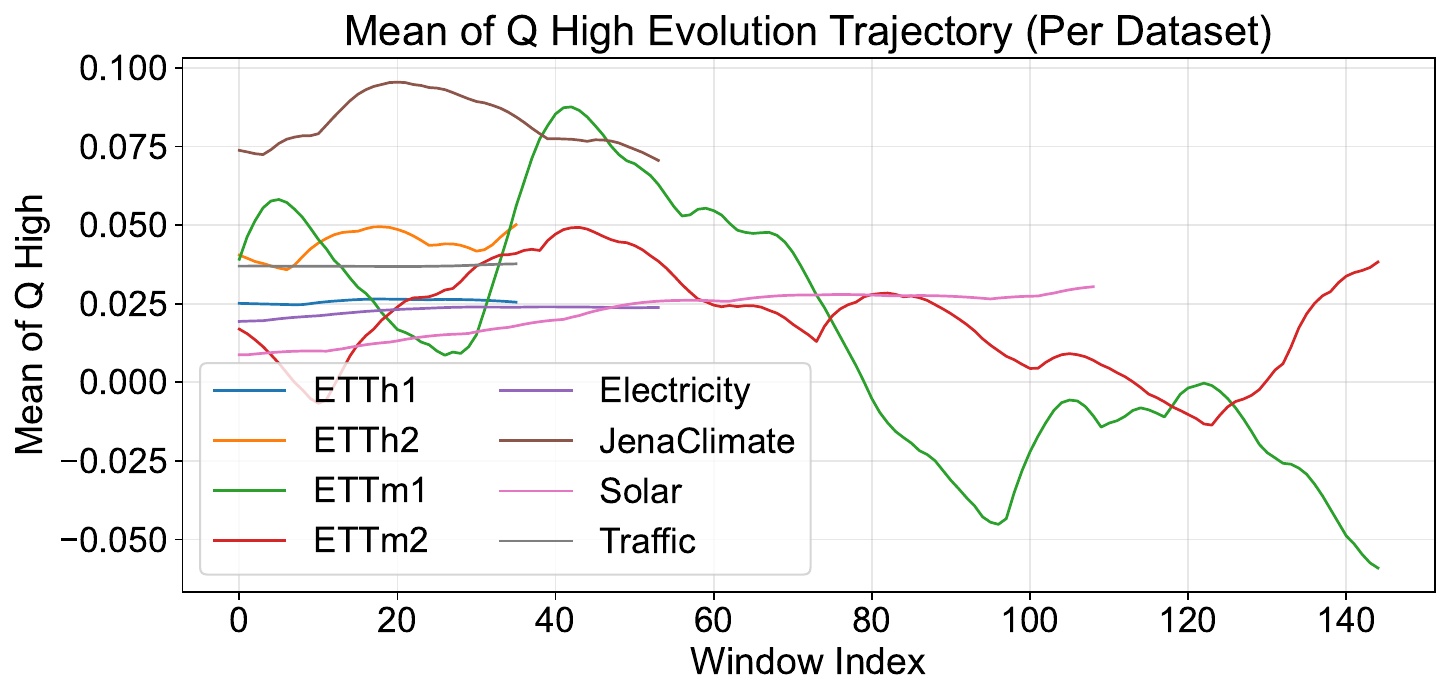}
   \caption{Online evolution of the upper-side margin $q_{\text{hi}}$ across the test windows (seed $2026$, all eight benchmarks). $q_{\text{hi}}>0$ on every window; it falls toward $0$ when the upper side is over-covered.}
   \label{fig:q-traj-hi}
\end{figure}

\paragraph{B.7. Online $q$ trajectory (D3).}
Figure~\ref{fig:q-traj-lo} and Figure~\ref{fig:q-traj-hi} trace the online evolution of $q_{\text{lo}}$ and $q_{\text{hi}}$ across the test windows (seed $2026$; all eight benchmarks). Two facts stand out. First, $q_{\text{lo}}<0$ and $q_{\text{hi}}>0$ hold on every window of every dataset, confirming the asymmetric shrink/widen structure is preserved online. Second, the margins stabilise almost immediately after deployment: the per-window std of $q_{\text{lo}}$ is below $0.004$ on six of eight datasets (the two exceptions, ETTm1 and ETTm2, still settle within $\approx 0.02$--$0.04$ and reflect genuine horizon-varying difficulty rather than drift). The cumulative \textsc{EC} stays within $[0.889,0.919]$ across the whole test split, consistent with B.6. The lower margin lifts toward $0$ whenever its side becomes over-covered (interval shrink), an effect visible window-by-window in Figure~\ref{fig:q-traj-lo}.

\begin{table}[t!]
   \centering
   \caption{Backbone-controlled comparison: identical trained weights under each arm, eight datasets, mean over three seeds (EC $\pm$ s.d.\ across seeds; s.d.\ of WS $\le 0.012$). ``+f.s.'': with the $\lceil(n+1)(1-\alpha)\rceil$ order statistic.}
   \label{tab:app-b9}
   \small
   \setlength{\tabcolsep}{3pt}
   \begin{tabularx}{\columnwidth}{@{}l*{4}{Y}@{}}
      \toprule
      Arm & \textsc{EC}$\rightarrow$0.9 & \textsc{CE}$\downarrow$ & \textsc{MPIW}$\downarrow$ & \textsc{WS}$\downarrow$ \\
      \midrule
      \multicolumn{5}{@{}l}{\emph{LaCQF backbone}} \\
      NC                 & .879$\pm$.002 & .017 & 1.430 & 2.149 \\
      SC                 & .857$\pm$.003 & .028 & 1.436 & 2.226 \\
      ACI                & .855$\pm$.003 & .029 & 1.436 & 2.233 \\
      SC+f.s.            & .904          & --   & 1.725 & 2.293 \\
      Per-side static    & .846          & --   & --    & 2.423 \\
      \textbf{LaCQF}     & \textbf{.897$\pm$.002} & \textbf{.007} & 1.490 & \textbf{2.132} \\
      \midrule
      \multicolumn{5}{@{}l}{\emph{PatchTST backbone}} \\
      SC                 & .867 & -- & 1.46 & 2.15 \\
      ACI                & .865 & -- & 1.46 & 2.15 \\
      \textbf{LaCQF}     & .911 & -- & 1.56 & \textbf{2.07} \\
      \bottomrule
   \end{tabularx}
\end{table}

\paragraph{B.8. Full metric grid and per-dataset results.}
Table~\ref{tab:app-fullgrid} completes the main-paper grid (Table~\ref{tab:main}) with all eight reported metrics, including the stability metrics (\textsc{CCV}, \textsc{CD}) and the miss-indicator autocorrelation (\textsc{MACF}), as means $\pm$ std over the eight benchmarks. LaCQF attains the best \textsc{EC} and \textsc{CE}, and its coverage drift ($0.076$) and miss-indicator autocorrelation ($0.262$, second only to uncalibrated AR) are among the lowest of any method that actually reaches nominal coverage, so the per-side updates also stabilise coverage \emph{over time}, in addition to matching the target on average. Table~\ref{tab:app-perds} breaks the grid down per dataset (\textsc{EC} and \textsc{WS}): LaCQF's coverage stays within $0.013$ of the nominal level on every dataset (the largest gap is ETTh2, $0.887$), which no backbone$\times$calibration pair achieves.

\begin{table*}[t!]
   \centering
   \caption{Per-dataset LaCQF calibration hyperparameters used in the main results: dual-ascent step $\gamma$, EMA decay $\rho$, sign-constraint relaxation $\kappa_{\min}$, and decomposition mode.}
   \label{tab:app-hyper}
   \small
   \begin{tabularx}{\textwidth}{l*{4}{Y}}
      \toprule
      Dataset     & $\gamma$ & $\rho$ & $\kappa_{\min}$ & Decomp.          \\
      \midrule
      ETTh1       & 0.01     & 0.90   & 0               & \textsc{fourier} \\
      ETTh2       & 0.10     & 0.90   & 0               & \textsc{fourier} \\
      ETTm1       & 0.20     & 0.85   & $-0.5$          & \textsc{ma}      \\
      ETTm2       & 0.10     & 0.85   & $-0.5$          & \textsc{ma}      \\
      JenaClimate & 0.07     & 0.85   & $-0.5$          & \textsc{ma}      \\
      Electricity & 0.01     & 0.90   & 0               & \textsc{ma}      \\
      Traffic     & 0.01     & 0.90   & 0               & \textsc{ma}      \\
      Solar       & 0.01     & 0.90   & 0               & \textsc{ma}      \\
      \bottomrule
   \end{tabularx}
\end{table*}

\paragraph{B.9. Backbone-controlled comparison and rebuttal experiments.}
Table~\ref{tab:main} compares forecasting systems, so it confounds the backbone with the calibration rule. To isolate the rule, we train \emph{one} LaCQF backbone (\textsc{RevIN}, decomposition, linear AR quantile head, Lagrangian loss) per dataset and seed and deploy the \emph{same weights} under each arm: NC (raw quantiles), SC (per-cell split conformal, frozen), ACI, and LaCQF's per-side online update. Table~\ref{tab:app-b9} reports the eight-dataset means over seeds $\{2026, 2027, 2028\}$ (main paper, Table~\ref{tab:controlled}), together with two further arms: SC with the finite-sample order-statistic correction, and static per-side (signed-score) conformal quantiles, the asymmetric component on which Conformal PID builds. Repeating the comparison with a PatchTST backbone gives the same ordering (bottom block).

\emph{Why SC and ACI under-cover.} With non-overlapping windows each cell has about $36$ validation scores, and the uncorrected empirical quantile under-covers at every horizon (EC $0.85/0.87/0.84/0.83$ for horizons 1--8/9--24/25--48/49--96). Validation--test drift is small (ETTh1 Kolmogorov--Smirnov statistic $0.07$). The ACI arm runs $\sigma\leftarrow\mathrm{clip}(\sigma+0.01(\mathrm{err}-\alpha),0.01,100)$ with $\mathrm{err}$ the fraction of missed cells in a window, updating $\sigma$ only after the window is scored; over about $36$ non-overlapping test windows this step barely moves $\sigma$, so ACI $\approx$ SC. LaCQF starts from the same warm start and corrects it from $H\cdot V$ pooled indicators per side. At matched coverage the width comparison reverses: SC+f.s.\ needs MPIW $1.725$ to reach EC $0.904$, against $1.490$ for LaCQF at $0.897$; with SC at $\alpha^{*}=0.02$ (EC $\ge 0.89$), LaCQF's MPIW is $1.13$ vs.\ $1.45$ on Electricity and $1.35$ vs.\ $1.83$ on Traffic, while the two tie on ETTm2 and JenaClimate. Halving the validation split changes LaCQF's EC only from $0.906$ to $0.904$.

\emph{Horizon sweep.} Table~\ref{tab:horizon} reports the Winkler score of LaCQF and SC as the horizon grows. The two tie at $H=8$, and LaCQF's advantage grows with $H$.

\emph{Update granularity and injected drift.} Table~\ref{tab:granularity} compares the pooled per-side update with per-horizon, per-variable, and per-cell versions, and reports the margin shifts under three injected drifts. Differences in granularity are small; per-variable and per-cell updates help slightly on JenaClimate, where shifts are variable-specific. Under drift, the pooled rule moves the side that needs it: an upward one-sided shift moves almost only $q_{\text{hi}}$, a downward level shift moves $q_{\text{lo}}$ inward and $q_{\text{hi}}$ slightly down, and a variance increase widens both sides equally.

\section{Implementation Details}
\label{app:implementation}

\paragraph{Hyperparameters.}
All experiments use $\alpha=0.1$ with quantile levels $[0.05, 0.95]$, $q_{\max}=\infty$, decomposition kernel size $25$, and the Lagrangian-loss weights $\lambda_{\text{pin}}=1.0$, $\lambda_{\text{lo}}=\lambda_{\text{up}}=0.1$, $\lambda_{\text{cross}}=0.05$ (equal side weights, the consistent regime of Theorem~\ref{thm:consistency}). The per-dataset calibration settings are listed in Table~\ref{tab:app-hyper}.

\paragraph{Metric definitions.}
All metrics are computed on the held-out test split at nominal level $1-\alpha=0.9$ with quantile levels $\tau_{\text{lo}}=0.05$, $\tau_{\text{hi}}=0.95$. \emph{QL}: mean pinball loss over the two levels. \emph{EC}: fraction of test cells with $Y\in[\text{lower},\text{upper}]$. \emph{CE}: $|\widehat{\Pr}(Y\le \hat q_{0.95}) - 0.95|$, the absolute one-sided coverage error at the upper level. \emph{MPIW}: mean interval width $\overline{\text{upper}-\text{lower}}$. \emph{WS}: interval (Winkler) score $(u-l) + \tfrac{2}{\alpha}\bigl[(l-Y)_+ + (Y-u)_+\bigr]$ averaged over cells. \emph{CCV}: coefficient of variation ($\mathrm{std}/\mathrm{mean}$) of per-window empirical coverage across test windows. \emph{CD}: mean absolute change of the binary coverage indicator between consecutive time steps, averaged over (window, variable). \emph{MACF}: lag-$1$ autocorrelation of the binary miss indicator along the time axis, averaged over (window, variable); values near $0$ mean misses occur independently rather than in clusters. Lower is better for all except EC, which targets $0.9$.

\paragraph{Baseline calibrators.}
\textsc{SC} computes, for every cell, the empirical $(1-\alpha)$-quantile (linear interpolation, no finite-sample correction) of the scores $\max(\hat Y^{\mathrm{lo}}-Y, Y-\hat Y^{\mathrm{hi}})$ on the validation split and applies it symmetrically. The \textsc{ACI} baseline runs the radius recursion $\sigma \leftarrow \mathrm{clip}\bigl(\sigma + \gamma_{\textsc{aci}}(\mathrm{err}-\alpha),\, 0.01,\, 100\bigr)$ on the interval $[\hat Y^{\mathrm{lo}}-\sigma,\hat Y^{\mathrm{hi}}+\sigma]$ with $\gamma_{\textsc{aci}}=0.01$ on all datasets, where $\mathrm{err}$ is the fraction of a window's cells that are missed; $\sigma$ is warm-started by split conformal and updated only after a window has been scored, and test windows do not overlap, so no test label is used before its interval is evaluated. We did not tune $\gamma_{\textsc{aci}}$ per dataset; LaCQF's $\gamma$ is tuned per dataset (Table~\ref{tab:app-hyper}). In a preliminary six-dataset version of the backbone-controlled study, selecting the \emph{oracle} best $\gamma_{\textsc{aci}}$ per dataset from a sweep over $[0.005, 0.2]$ did not close the gap to the per-side rule, and the coverage-optimal $\gamma_{\textsc{aci}}$ was at or near $0.005$--$0.01$ on most datasets, so the fixed setting is not unfavourable to ACI.

\paragraph{Data preprocessing.}
Each dataset is split chronologically into train / validation / test. The \textsc{Ett} family uses ratios $0.6/0.2/0.2$; the others use $0.7/0.1/0.2$. A standard scaler is fitted on the concatenation of train and validation only; the test split is unseen by the scaler. Inputs are windows of length $L=336$ and the target is the next $H=96$ steps; training windows use stride $1$, and validation and test windows are non-overlapping (stride $H$).

\paragraph{Software environment.}
The backbone$\times$calibration grid and the ablations use seed $2026$; the backbone-controlled study uses seeds $\{2026,2027,2028\}$ (\texttt{SEED\_LIST} in the experiment script). The model is trained on \texttt{cuda:0}; data is kept on \texttt{cpu}. Batch size $32$, training steps $500$, optimiser AdamW with learning rate $10^{-3}$ and StepLR(step=$15$, $\gamma=0.996$). Early stopping with patience $5$ and $\delta=0.01$.

\end{document}